%% file: main.tex
\pdfoutput=1
\documentclass[10pt,twocolumn,letterpaper]{article}

\usepackage[pagenumbers]{cvpr}

\input{preamble}

\definecolor{cvprblue}{rgb}{0.21,0.49,0.74}
\usepackage[breaklinks,colorlinks,allcolors=cvprblue]{hyperref}

\def\confName{CVPR}
\def\confYear{2027}

\title{Anchor Collapse: Overfit Regressors Make\\Generative Downscaling Overconfident}

\author{
Xi Wu\textsuperscript{1} \quad
Xuekang Zhu\textsuperscript{2} \quad
Hao Guo\textsuperscript{1} \quad
Zetian Wang\textsuperscript{1}\\
Xianxuan Lin\textsuperscript{3} \quad
Mengchu Zhao\textsuperscript{3} \quad
Wangda Zhu\textsuperscript{1,$*$}\\[4pt]
\textsuperscript{1}The Hong Kong Polytechnic University \quad
\textsuperscript{2}Ant Group\\
\textsuperscript{3}Nanjing University of Information Science and Technology\\
{\tt\small xi5757.wu@polyu.edu.hk, wangda.zhu@polyu.edu.hk}
}

\begin{document}
\twocolumn[{
\renewcommand\twocolumn[1][]{#1}%
\maketitle
\input{fig/teaser}
}]
\blfootnote{$^*$Corresponding author.}

\input{sec/0_abstract}
\input{sec/1_intro}
\input{sec/2_related}
\input{sec/3_method}
\input{sec/4_testbed}
\input{sec/5_experiments}
\input{sec/6_conclusion}
{
    \small
    \bibliographystyle{ieeenat_fullname}
    \bibliography{refs}
}

\input{sec/X_suppl}

\end{document}

%% file: preamble.tex
\usepackage{caption}
\usepackage{graphicx}
\usepackage{amsmath,amssymb}
\usepackage{booktabs}
\usepackage{xspace}
\usepackage{pifont}
\usepackage{tikz}
\usetikzlibrary{arrows.meta,positioning,fit,calc,shapes.geometric,backgrounds,decorations.pathreplacing}

\newcommand{\pending}[1]{#1}

\newcommand{\method}{CFA\xspace}
\newcommand{\Gp}{G2$'$\xspace}
\newcommand{\bench}{DualPath-S2S\xspace}

\newcommand{\Tm}{$T_{2\mathrm{m}}$\xspace}

\newcommand{\bfx}{\mathbf{x}}
\newcommand{\bfy}{\mathbf{y}}
\newcommand{\bfz}{\mathbf{z}}
\newcommand{\bfr}{\mathbf{r}}
\newcommand{\bmu}{\boldsymbol{\mu}}

\newcommand\blfootnote[1]{%
  \begingroup
  \renewcommand\thefootnote{}\footnote{#1}%
  \addtocounter{footnote}{-1}%
  \endgroup
}

%% file: fig/teaser.tex
\vspace{-12pt}
\begin{center}
\centering
\captionsetup{type=figure}
\includegraphics[width=0.98\textwidth]{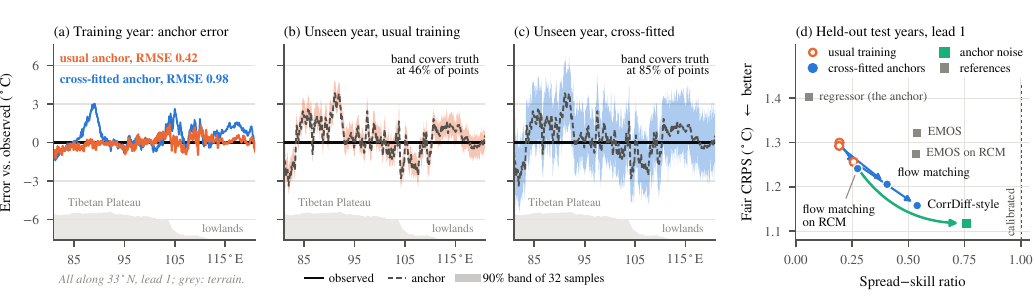}
\captionof{figure}{\textbf{Anchor collapse and its remedy.} A two-stage generator samples residuals around a regression \emph{anchor}. \textbf{(a)} On a training date, the overfit regressor's anchor (orange) is almost exact, so a generator trained the usual way sees only tiny residuals; a cross-fitted anchor (blue), predicted by a regressor that never saw this year, has errors of a more realistic size. \textbf{(b)} On an unseen date the anchor is off by several degrees, yet the usual generator keeps its samples close to it: the 90\% band of 32 samples covers the observation at only 46\% of the points along the transect. \textbf{(c)} Trained on cross-fitted anchors, the same generator covers it at 85\% (anchor noise: 95\%). Panels (a--c) show the difference from the observation along 33$^\circ$N at lead 1, for a training date in 2012 and the validation date of median anchor error. \textbf{(d)} On two held-out test years, cross-fitted anchors (blue) and anchor noise (green) move three generators toward calibrated spread and lower CRPS. CorrDiff-style points are means over three seeds; flow-matching points are one seed.}
\label{fig:teaser}
\end{center}%

%% file: sec/0_abstract.tex
\begin{abstract}
Two-stage generators, in which a regressor predicts an \emph{anchor} and a diffusion or flow model samples the residual around it, underpin CorrDiff-style weather downscaling and residual diffusion for super-resolution. We identify a failure mode that appears when training data are scarce. The generator learns how wrong the anchor can be from the training set, exactly where an overfit regressor is almost never wrong. On new data it then collapses onto the anchor and produces sharp, plausible and badly overconfident ensembles. We call this \emph{anchor collapse} and show that it is predictable: across regressor checkpoints and architectures, the generator's spread--skill ratio tracks the regressor's ratio of training to held-out error, a diagnostic that costs one evaluation. The fix is to train the generator on anchors that are wrong the way test-time anchors are. \emph{Cross-fitted anchoring} gives every training year the anchor of a regressor that never saw it; it sets aside no data, needs no error model, and leaves inference unchanged.
\pending{On \bench, a testbed that downscales 1.5$^\circ$ subseasonal forecasts to 0.0625$^\circ$ observations over China, directly or through a regional climate model (RCM), cross-fitting lowers the test CRPS of a CorrDiff-style generator at the first lead by 8\%, and anchor noise, scaled by the same diagnostic and tuned on the validation year, by 11\%, while at least doubling its spread--skill ratio. The collapse also distorts an old question: once it is removed, generators here gain nothing from the costly RCM at the leads we compare, although regression still benefits from it at short leads.}
\end{abstract}

%% file: sec/1_intro.tex
\section{Introduction}
\label{sec:intro}

This paper began with a result that made no sense. We had trained a CorrDiff-style residual diffusion model~\cite{mardani2025corrdiff} to turn coarse subseasonal temperature forecasts into 6-km ensembles, a $\times$24 super-resolution problem. Training converged, and the ensemble mean was almost as accurate as the regressor underneath. \pending{Yet the ensemble spread was one fifth of the ensemble error, and the best probabilistic forecast on our validation year came from EMOS~\cite{gneiting2005emos}, a Gaussian with four parameters per pixel.}

The diffusion model was not at fault. The problem lay in what we had shown it. Like many conditional generators for hard inverse problems, ours works in two stages. A regressor first predicts a deterministic estimate, the \emph{anchor}, and a generative model then adds what the anchor misses. The same split is used in weather downscaling~\cite{mardani2025corrdiff,sun2025china3km,fotiadis2025afm}, in image restoration, where a restoration network precedes a diffusion prior~\cite{lin2024diffbir}, and in residual-diffusion super-resolution~\cite{shang2024resdiff}. In all of them the generator is trained on anchors computed on the same samples the regressor was fitted on. If the regressor overfits, those residuals are small, and the generator learns that the anchor is almost always right. At test time the anchor is much further from the truth, but the generator still adds only a thin layer of noise around it: along one transect, its 90\% band misses the observation at more than half of the points (\cref{fig:teaser}a,b). We call this \emph{anchor collapse}. It is easy to miss, because training curves and the ensemble mean look healthy; only the calibration of the ensemble reveals it.

The symptom has been noticed before. Adaptive flow matching scales its noise with the regressor's validation error~\cite{fotiadis2025afm}, ArchesWeatherGen fine-tunes its generator on a year withheld from the deterministic model~\cite{couairon2024archesweather}, and ReMatch transports training residuals toward those of a held-out split~\cite{kim2026rematch}. Each fix spends data the regressor cannot learn from, or models the error. Our remedy needs neither, and it is old: stacked generalization~\cite{wolpert1992stacked} and cross-fitting~\cite{chernozhukov2018double} train a second-stage model on \emph{out-of-fold} outputs of the first. In \emph{cross-fitted anchoring} (\method), each training year receives its anchor from a regressor fitted without that year. Every year thus trains both stages, the generator sees anchor errors of realistic size and structure, and nothing changes at inference.

We study the collapse where it hurt us. Subseasonal-to-seasonal (S2S) forecasts support heat-risk, energy and agricultural decisions weeks ahead~\cite{vitart2017s2s,white2017potential}, but they are archived on grids of about 1.5$^\circ$ and carry terrain-dependent biases~\cite{vitart2018s2s,vannitsem2021statistical}. Reforecast archives are also short, with a few hundred initializations per lead, so a high-capacity regressor can nearly memorize them. We assemble \bench, which pairs four-member CMA reforecasts at 1.5$^\circ$ with 0.0625$^\circ$ CLDAS analyses of 2-m temperature over China at pentad leads 1--6. \pending{At the first lead, the anchor's RMSE is 0.49\,$^\circ$C on the training years and 2.52\,$^\circ$C on the validation year. When we retrain the regressor and stop it at different epochs, the spread--skill ratio of the generator built on it follows this ratio almost one to one (\cref{fig:mechanism}).} What the regressor memorizes, the generator inherits.

\pending{On two held-out test years, cross-fitting lowers the CRPS of the CorrDiff-style generator at the first lead from 1.256 to 1.158\,$^\circ$C and raises its spread--skill ratio from 0.26 to 0.54; anchor noise at 1.5 times the held-out error level, chosen on the validation year, reaches 1.118\,$^\circ$C (\cref{fig:teaser}d, \cref{tab:test}).} The benefit is largest where the anchor is most overfit and shrinks at longer leads, where the regressor memorizes less; at one of six leads it turns into a small loss.

The testbed also lets us revisit an older question. Meteorology has a physics-based route to high resolution: a regional climate model (RCM) such as CWRF~\cite{liang2012cwrf,liang2019cwrfchina} can downscale the forecast dynamically before any learning takes place, at a large computational cost. Whether this stage is worth running has been debated for decades~\cite{murphy1999evaluation,spekat2011climate,giorgi2019thirty}, and recent generative refiners are often built on top of it~\cite{lopezgomez2025dynamical}. \bench includes CWRF downscalings of the same initializations, so both routes can be scored against the same observations. An RCM gives a better first guess, and a collapsed generator can do little more than inherit that guess, so the comparison is informative only once the collapse is removed. \pending{We find that the RCM helps regression at short leads, an advantage that is gone by lead 6. Cross-fitted generators, in contrast, do better on the direct pathway than on the RCM pathway on the test years.}

\noindent In summary, we make three contributions.
\begin{itemize}
\item We make \textbf{anchor collapse} measurable: in a controlled sweep, the spread--skill ratio of a two-stage generator follows the anchor gap $\rho$, the ratio of the regressor's training to held-out error, an inexpensive diagnostic; a weaker regressor can thus yield the better generator (\cref{sec:collapse,sec:exp_mechanism}).
\item We propose \textbf{cross-fitted anchoring}, which trains the generator on realistic anchor errors without sacrificing data or modelling the error, and a noise variant scaled by the measured gap. Both are training-only and improve the CRPS and calibration of a CorrDiff-style generator on held-out years (\cref{sec:crossfit,sec:exp_test,sec:exp_remedies}).
\item We set up \textbf{\bench}, a testbed that pairs a direct and a dynamical pathway on one observational target, and use it to show that the value of an RCM depends on the refiner that follows it (\cref{sec:testbed,sec:exp_rcm}).
\end{itemize}

%% file: sec/2_related.tex
\section{Related Work}
\label{sec:related}

\paragraph{Regress first, then generate.}
Learning $p(\bfy\mid\bfx)$ directly is difficult when input and target are far apart, so many systems split the task. CorrDiff trains a regression U-Net and then a diffusion model on its residual~\cite{mardani2025corrdiff}, a recipe since scaled to 3\,km over China~\cite{sun2025china3km}. Stochastic and adaptive flow matching encode the input into a base state close to the target and transport it with a flow; the adaptive variant also ties the noise level to the encoder's error~\cite{fotiadis2025afm}. In vision, DiffBIR places a restoration module before a diffusion prior~\cite{lin2024diffbir}, and ResDiff lets a CNN predict low-frequency content before a diffusion model adds the rest~\cite{shang2024resdiff}. These works establish that the split helps; the next paragraph turns to its weak point.

\paragraph{Training on cleaner conditions than testing.}
Anchor collapse belongs to a family of train--test mismatches in the conditioning signal, alongside exposure bias in sequence models~\cite{bengio2015scheduled} and along the diffusion chain~\cite{ning2023input}. Cascaded diffusion models corrupt the low-resolution condition with noise or blur during training~\cite{ho2022cascaded}. In two-stage weather generators the mismatch has been noticed and patched. AFM notes that the regression stage may overfit and ties its noise scale to the regressor's validation error~\cite{fotiadis2025afm}. ArchesWeatherGen attributes under-dispersion to the smaller residuals of an overfit deterministic model and fine-tunes on a withheld year, combined with noise scaling~\cite{couairon2024archesweather}. ReMatch, aimed at bias between data sources, transports in-sample residuals toward those of a held-out calibration split~\cite{kim2026rematch}; it corrects the residual targets, whereas cross-fitting corrects the anchors, so the two are complementary. These fixes withhold data from the regressor or model the error. We instead make the mismatch the object of study, measure it by $\rho$, and remove it with the logic of stacked generalization~\cite{wolpert1992stacked} and double machine learning~\cite{chernozhukov2018double}: every year is held out once, so no data is lost and the errors keep their true magnitude and structure. We also test anchor noise scaled by the measured gap (\cref{sec:exp_remedies}).

\paragraph{Learned downscaling and S2S post-processing.}
Downscaling was framed as super-resolution by DeepSD~\cite{vandal2017deepsd}, followed by CNN, U-Net, transformer and state-space regressors~\cite{sha2020unet,liang2021swinir,zhong2024transformer,liu2024mambads}, including terrain-aware models for forecasts over China~\cite{han2021deep,ding2024unrnet,wu2026staukan}. Vision venues have studied observation-guided and arbitrary-scale variants~\cite{liu2024hyperds,tu2025sgd,tu2025mods}. Diffusion and flow models now dominate probabilistic downscaling~\cite{watt2024generative,tomasi2025ldm,aich2026conditional,wetherell2026flow} and have reached S2S temperature and wind~\cite{pyrina2026joint,springenberg2026diffscale}. Classical post-processing, in particular quantile mapping~\cite{wood2004hydrologic,cannon2015qdm} and EMOS~\cite{gneiting2005emos}, remains hard to beat at these leads~\cite{vannitsem2021statistical,pyrina2026joint}, and we treat it as the reference to be beaten. Existing benchmarks cover global forecasting~\cite{rasp2024weatherbench2}, S2S prediction~\cite{nathaniel2024chaosbench} and RCM emulation~\cite{rampal2026cordexmlbench}, each from a single input source.

\paragraph{Is the regional model worth running?}
Climate science has long compared statistical downscaling of global-model output with dynamical downscaling by an RCM. The two often reach similar skill~\cite{murphy1999evaluation}, inserting an RCM before the statistical step changes little~\cite{spekat2011climate}, and the added value of RCMs varies with region and variable~\cite{giorgi2019thirty}. Those comparisons used regression-type methods. Recent generative work instead builds on the RCM, either emulating it~\cite{mardani2025corrdiff,rampal2026cordexmlbench} or refining its output~\cite{lopezgomez2025dynamical,rastogi2025complementing}, so the RCM's own contribution is never isolated. \bench scores both routes against the same observations for the same initializations.

%% file: sec/3_method.tex
\section{Anchor Collapse and How to Prevent It}
\label{sec:method}

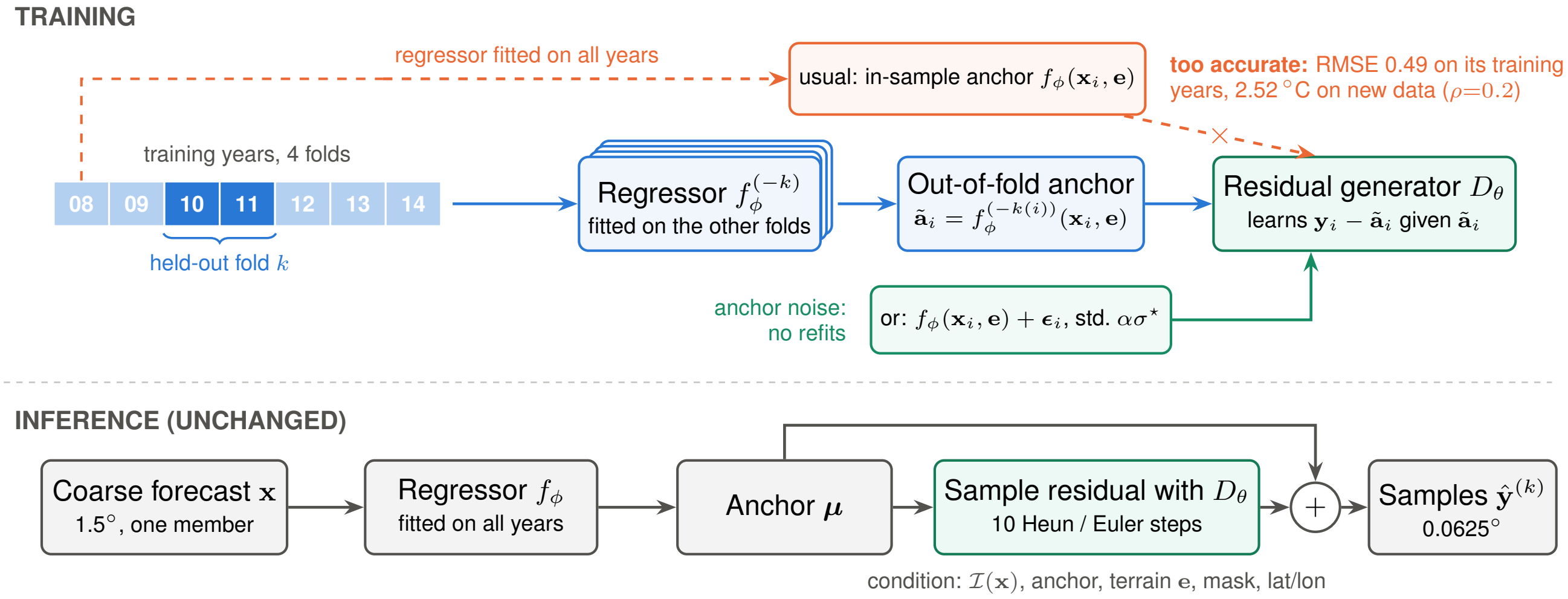
\begin{figure*}[t]
\centering
\resizebox{\linewidth}{!}{\input{fig/method}}
\caption{\textbf{Cross-fitted anchoring (\method).} \emph{Training:} the usual recipe (orange) gives the generator anchors from a regressor that has seen the same years, so the residuals it learns are far too small. We instead split the training years into folds and give every year the anchor of a regressor fitted without it (blue); anchor noise (green) is a cheaper alternative. \emph{Inference} is the usual two-stage pipeline, with the regressor fitted on all years.}
\label{fig:method}
\end{figure*}

\subsection{Two-stage residual generation}
\label{sec:fm}
Let $\bfx$ be a degraded or coarse input, $\mathbf e$ an optional static guide (terrain, in our case) and $\bfy$ the target. A regressor $f_\phi$ produces the anchor $\mathbf a=f_\phi(\bfx,\mathbf e)$. A generator then models the standardized residual $\bfr=(\bfy-\mathbf a-m_r)/s_r$, where $m_r$ and $s_r$ are the mean and standard deviation of the training residuals, conditioned on $\mathbf c=[\mathcal I(\bfx),\mathbf a,\mathbf e]$ with $\mathcal I$ an interpolation to the target grid. A sample is $\hat\bfy=\mathbf a+s_r\bfr+m_r$. We consider two generator families. With an EDM denoiser~\cite{karras2022edm} this is the CorrDiff recipe~\cite{mardani2025corrdiff}; with conditional flow matching~\cite{lipman2023flow} it is close to stochastic flow matching~\cite{fotiadis2025afm}.

\subsection{Anchor collapse}
\label{sec:collapse}
The usual recipe fits $f_\phi$ on a training set $\mathcal D$ and then trains the generator on the residuals $\bfy_i-f_\phi(\bfx_i)$ of the \emph{same} samples. Let $\sigma_\text{in}$ be the RMSE of the anchor on $\mathcal D$ and $\sigma_\text{out}$ its RMSE on unseen data, and define the \emph{anchor gap}
\begin{equation}
\rho=\sigma_\text{in}/\sigma_\text{out},
\end{equation}
which is close to one for a regressor that generalizes and small for one that has memorized $\mathcal D$.
A generator that fits its training data learns residuals of scale $\sigma_\text{in}$. Because the anchor is also part of the condition, it learns in addition that this anchor can be trusted. At test time its samples therefore scatter around the anchor with a spread of roughly $\sigma_\text{in}$, while the error of their mean stays near $\sigma_\text{out}$. The spread--skill ratio (SSR), close to one for a calibrated ensemble, should then be of the order of $\rho$, and lower still if the generator memorizes part of the residual itself (\cref{sec:exp_rcm}). When $\rho\ll1$ the generator has collapsed onto the anchor (\cref{fig:teaser}a,b).

Three properties make the collapse easy to overlook. The training loss is unaffected, since the generator fits its training distribution well. The ensemble mean stays as accurate as the anchor. And individual samples look realistic, because the residual carries plausible fine-scale texture. What suffers is the width of the predictive distribution, and with it every proper score. Both diagnostics are inexpensive: $\rho$ needs one evaluation of the regressor on held-out data, and the SSR is a by-product of validation.

Collapse is most severe where a high-capacity regressor meets a small dataset. \pending{On \bench at lead 1, the anchor has $\sigma_\text{in}=0.49$\,$^\circ$C and $\sigma_\text{out}=2.52$\,$^\circ$C, so $\rho\approx0.20$, and the validation SSRs of the generators trained on it are 0.16 (flow matching) and 0.21 (EDM).}

\subsection{Cross-fitted anchoring}
\label{sec:crossfit}
If the generator trusts the anchor too much because it has only seen the anchor at its best, the remedy is to show it the anchor as it will be at test time. We partition $\mathcal D$ into $F$ folds. For each fold $k$, a regressor $f_\phi^{(-k)}$ with the same architecture and training recipe is fitted on the remaining folds, and every training sample $i$ receives the out-of-fold anchor
\begin{equation}
\tilde{\mathbf a}_i=f_\phi^{(-k(i))}(\bfx_i,\mathbf e),
\end{equation}
where $k(i)$ is the fold containing $i$. The generator, including its residual statistics $m_r$ and $s_r$, is trained on $\bfy_i-\tilde{\mathbf a}_i$ with $\tilde{\mathbf a}_i$ in the condition. At test time nothing changes: the anchor comes from $f_\phi$ fitted on all of $\mathcal D$ (\cref{fig:method}). This is stacking~\cite{wolpert1992stacked} applied to the anchor. The out-of-fold errors have the magnitude and the spatial structure of real anchor errors, and no noise level has to be chosen.

Folds must respect the dependence structure of the data. Ours are whole years ($F{=}4$; 2008--09, 2010--11, 2012--13, 2014), so that ensemble members and neighbouring initializations of one season, which share or nearly share targets, never fall on both sides of a split. The cost is $F$ additional regressor fits, about three times the cost of training the EDM generator (\cref{sec:methods_compared}); sampling cost is unchanged.

\pending{On \bench, cross-fitting raises $\rho$ at lead 1 from 0.20 to 0.44, and the standard deviation of the residuals shown to the EDM generator from 0.45 to 1.09\,$^\circ$C.} Cross-fitting thus closes only part of the gap: the out-of-fold anchor is still more than twice as accurate on the training years as on the validation year (1.10 against 2.52\,$^\circ$C). Years differ in difficulty, and fold regressors still see neighbouring years of the same climate, so some under-dispersion remains; this motivates the alternative below.

\paragraph{A simpler alternative: anchor noise.} The analysis suggests that any training scheme which exposes the generator to anchor errors of realistic size should help. The simplest is to perturb the in-sample anchor with noise, $\tilde{\mathbf a}_i=f_\phi(\bfx_i,\mathbf e)+\boldsymbol\epsilon_i$, as in the conditioning augmentation of cascaded diffusion~\cite{ho2022cascaded}. We draw $\boldsymbol\epsilon_i$ as spatially smoothed Gaussian noise, redrawn at every step, with standard deviation $\alpha\sigma^\star$, where $\sigma^\star=(\sigma_\text{out}^2-\sigma_\text{in}^2)^{1/2}$ makes the perturbed anchor match the held-out error level on average ($\alpha{=}1$). Anchor noise needs one held-out evaluation of the regressor instead of $F$ refits, but its errors have neither the structure of real ones nor their dependence on the input. We find that a moderate inflation, $\alpha{=}1.5$, works best on the validation year. A plausible reason is that smooth noise is easier to tell apart from signal than a real anchor error, so the generator discounts part of it. We compare both remedies in \cref{sec:exp_remedies}.

%% file: fig/method.tex
\definecolor{cO}{HTML}{EB6834}\definecolor{cB}{HTML}{2A78D6}\definecolor{cA}{HTML}{1BAF7A}
\definecolor{cI}{HTML}{52514E}\definecolor{cG}{HTML}{8A8984}
\begin{tikzpicture}[
  font=\sffamily\small, >={Stealth[length=2.2mm]},
  box/.style={draw=#1, line width=0.8pt, rounded corners=3pt, fill=#1!7, align=center,
              minimum height=1.05cm, inner sep=3pt},
  box/.default=cI,
  yr/.style={draw=white, line width=0.6pt, fill=#1, minimum width=0.62cm, minimum height=0.5cm,
             inner sep=0pt, font=\sffamily\scriptsize\bfseries, text=white},
  lane/.style={font=\sffamily\footnotesize\bfseries, anchor=west, text=cI},
  note/.style={font=\sffamily\scriptsize, text=cI, align=center},
  arr/.style={->, line width=0.9pt, draw=#1}, arr/.default=cI]

\node[lane] at (-0.25,4.25) {TRAINING};
\foreach \y/\f [count=\i] in {08/1,09/1,10/2,11/2,12/3,13/3,14/4}{
  \ifnum\f=2 \node[yr=cB] (y\i) at (0.62*\i,2.15) {\y};
  \else \node[yr=cB!35] (y\i) at (0.62*\i,2.15) {\y}; \fi}
\node[note, above=1pt of y4] {training years, 4 folds};
\draw[decorate, decoration={brace, amplitude=3pt, mirror}, cB, line width=0.7pt]
  ([yshift=-2pt]y3.south west) -- ([yshift=-2pt]y4.south east) node[midway, below=3pt, note, text=cB] {held-out fold $k$};

\foreach \d in {0.18,0.12,0.06}{\node[box=cB, minimum width=2.6cm, fill=white] at ($(7.55,2.15)+(\d,\d)$) {};}
\node[box=cB, minimum width=2.6cm] (freg) at (7.55,2.15) {Regressor $f_\phi^{(-k)}$\\[-1pt]\scriptsize fitted on the other folds};
\draw[arr=cB] (y7.east) ++(0.12,0) -- (freg.west);

\node[box=cB, minimum width=2.75cm] (oof) at (11.15,2.15) {Out-of-fold anchor\\[-1pt]\scriptsize $\tilde{\mathbf a}_i=f_\phi^{(-k(i))}(\bfx_i,\mathbf e)$};
\draw[arr=cB] (freg.east) ++(0.18,0) -- (oof.west);

\node[box=cA!70!black, minimum width=3.0cm, fill=cA!8] (gen) at (15.0,2.15) {Residual generator $D_\theta$\\[-1pt]\scriptsize learns $\bfy_i-\tilde{\mathbf a}_i$ given $\tilde{\mathbf a}_i$};
\draw[arr=cB] (oof.east) -- (gen.west);

\node[box=cO, minimum width=2.75cm, minimum height=0.8cm, fill=cO!6] (ins) at (10.55,3.55)
  {\scriptsize usual: in-sample anchor $f_\phi(\bfx_i,\mathbf e)$};
\node[font=\sffamily\scriptsize, text=cO, anchor=west, align=left] at ([xshift=4pt]ins.east)
  {\textbf{too accurate:} RMSE 0.49 on its training\\ years, 2.52\,$^\circ$C on new data ($\rho{=}0.2$)};
\draw[arr=cO, dashed] (ins.south east) ++(-0.25,0) -- ([xshift=-0.55cm]gen.north) node[midway, fill=white, inner sep=0.5pt, text=cO, font=\normalsize\bfseries] {$\times$};
\draw[arr=cO, dashed] (4.0,3.55) -- (ins.west) node[pos=0.0, above, note, text=cO, anchor=south west] {regressor fitted on all years};
\draw[cO, line width=0.8pt, dashed] (y1.north) |- (4.0,3.55);

\node[box=cA!80!black, minimum width=2.75cm, minimum height=0.75cm, fill=cA!6] (noise) at (11.15,0.85)
  {\scriptsize or: $f_\phi(\bfx_i,\mathbf e)+\boldsymbol\epsilon_i$, std.\ $\alpha\sigma^\star$};
\node[note, anchor=east, text=cA!80!black, align=right] at ([xshift=-4pt]noise.west) {anchor noise:\\ no refits};
\draw[arr=cA!80!black] (noise.east) -| ($(gen.south)+(-0.6,0)$);

\draw[cG!50, line width=0.5pt, dash pattern=on 2pt off 2pt] (-0.25,0.15) -- (17.1,0.15);

\node[lane] at (-0.25,-0.3) {INFERENCE (UNCHANGED)};
\node[box, minimum width=2.75cm] (x) at (1.55,-1.25) {Coarse forecast $\bfx$\\[-1pt]\scriptsize 1.5$^\circ$, one member};
\node[box, minimum width=2.6cm] (reg) at (5.1,-1.25) {Regressor $f_\phi$\\[-1pt]\scriptsize fitted on all years};
\node[box, minimum width=2.4cm] (mu) at (8.5,-1.25) {Anchor $\bmu$};
\node[box=cA!70!black, minimum width=3.0cm, fill=cA!8] (smp) at (12.0,-1.25) {Sample residual with $D_\theta$\\[-1pt]\scriptsize 10 Heun / Euler steps};
\node[draw=cI, circle, line width=0.8pt, inner sep=0.5pt, minimum size=0.55cm] (plus) at (14.45,-1.25) {$+$};
\node[box, minimum width=2.1cm] (out) at (16.1,-1.25) {Samples $\hat\bfy^{(k)}$\\[-1pt]\scriptsize 0.0625$^\circ$};
\draw[arr] (x) -- (reg); \draw[arr] (reg) -- (mu); \draw[arr] (mu) -- (smp);
\draw[arr] (smp) -- (plus); \draw[arr] (plus) -- (out);
\draw[arr] (mu.north) -- ++(0,0.38) -| (plus.north);
\node[note, anchor=north] at (12.0,-1.85) {condition: $\mathcal I(\bfx)$, anchor, terrain $\mathbf e$, mask, lat/lon};
\end{tikzpicture}

%% file: sec/4_testbed.tex
\section{Testbed: \bench}
\label{sec:testbed}

\input{fig/pathways}

\subsection{Task and data}
\label{sec:task}
The task is to turn a coarse S2S forecast into a 6-km probabilistic forecast of pentad-mean 2-m temperature (\Tm) on a $768{\times}768$ grid (\cref{tab:data}). The input is not a blurred copy of the target, as in classical super-resolution, but a biased forecast of it. A refiner therefore has to correct the forecast as well as sharpen it, and only part of the target can be predicted at all.

\begin{table}[t]
\centering
\footnotesize
\setlength{\tabcolsep}{3pt}
\caption{\textbf{Data sources in \bench.} All fields are aggregated to pentad means and placed on a common $48^\circ{\times}48^\circ$ domain (9.97--57.91$^\circ$N, 80.97--128.91$^\circ$E). Mainland China land pixels define the evaluation mask.}
\label{tab:data}
\begin{tabular}{@{}lllcl@{}}
\toprule
Source & Grid & Size & Mem. & Role \\
\midrule
CMA S2S reforecast & 1.5$^\circ$ & $10{\times}32{\times}32$ & 4 & coarse input $\bfx$ \\
CWRF downscaling & 0.125$^\circ$ & $10{\times}384{\times}384$ & 4$^\dagger$ & RCM input $\bfz$ \\
CLDAS-V2.0 analysis & 0.0625$^\circ$ & $768{\times}768$ & -- & target $\bfy$ \\
ETOPO2 terrain & 0.0625$^\circ$ & $768{\times}768$ & -- & static $\mathbf{e}$ \\
\bottomrule
\end{tabular}\\[2pt]
{\scriptsize $^\dagger$Four physics configurations (cumulus and land-surface schemes), used as members.}
\end{table}

\paragraph{Two pathways.} The \emph{direct} pathway starts from CMA S2S reforecasts (BCC-CPS-S2Sv2)~\cite{vitart2017s2s,ren2023seamless} at 1.5$^\circ$, a factor of 24 from the target. The \emph{dynamical} pathway starts from CWRF~\cite{liang2012cwrf,liang2019cwrfchina} downscalings at 0.125$^\circ$, a factor of 2 from the target (\cref{fig:pathways}). The CWRF runs are existing hindcasts of the National Climate Center of China, driven by the same CMA S2S reforecasts for the same initialization dates; they were integrated on a Lambert-conformal East-Asian domain and we remap them to a regular latitude--longitude grid. Both pathways provide the same ten predictors (\Tm, precipitation, and temperature, winds and humidity at 200 and 850\,hPa) and four members per initialization. The members differ in kind. CMA has four lagged initializations. The four CWRF members differ in physics: a control run with the ECP cumulus and CSSP land-surface schemes, two runs with the KFeta and NSAS cumulus schemes, and one with the Noah land-surface scheme. They are therefore not paired one-to-one. Targets are CLDAS-V2.0 analyses at 0.0625$^\circ$; terrain is ETOPO2~\cite{etopo2}.

\paragraph{Samples and splits.} Lead $\ell\in\{1,\dots,6\}$ denotes the $\ell$-th non-overlapping five-day mean after initialization. There are 34 warm-season (May--August) initializations per year in 2008--2017, hence 136 samples per year, lead and pathway. We train on 2008--2014 (952 samples per lead), validate on 2015 (136) and reserve 2016--2017 (272) for a single final test. The dataset is small by vision standards, which is typical of reforecast archives and is the condition under which regressors overfit.

\subsection{Methods compared}
\label{sec:methods_compared}

\paragraph{Baselines.} We compare with bilinear interpolation of each pathway, per-pixel quantile mapping (QM)~\cite{wood2004hydrologic,cannon2015qdm} and per-pixel EMOS~\cite{gneiting2005emos}, all fitted on the training years, and with the regressors that serve as anchors: U-shaped KAN networks~\cite{li2025ukan} trained with an area-weighted $\ell_1$ loss on the coarse forecast ($\bmu$) or on the RCM field ($\bmu_z$). As further regression baselines we train U-Net~\cite{ronneberger2015unet} and SwinIR~\cite{liang2021swinir} on the same inputs and splits, predicting the residual to the interpolated forecast.

\paragraph{Generators.} All generators follow \cref{sec:fm} and differ only in anchor and input (\cref{tab:lt1}). On the flow-matching side, G1 and G-QM anchor on the interpolated and the quantile-mapped coarse forecast, and G2 on the interpolated RCM field, the dynamical-generative design~\cite{lopezgomez2025dynamical}. G3 and \Gp anchor on the regressors $\bmu$ and $\bmu_z$. On the EDM side, E3 is the CorrDiff recipe~\cite{mardani2025corrdiff} on the direct pathway and G2-EDM its dynamical-generative counterpart. ``+\method'' marks the same model trained with cross-fitted anchors.

\paragraph{An RCM probe.} To test whether a generator uses the RCM when it is offered, G4 adds the interpolated RCM field to the condition of G3, multiplied by a learned gate that depends on terrain, on the disagreement between RCM and anchor, and on lead. The RCM branch is dropped with probability 0.3 during training, so the same weights can be run with and without it. G5 receives the RCM field block-averaged to 1.5$^\circ$.

\paragraph{Training.}
Every generator is trained for 7{,}000 updates of 8 samples on random $384{\times}384$ crops, with AdamW, learning rate $10^{-4}$, cosine decay, and EMA; evaluation uses full fields. The two families use different U-Nets and samplers: 10 Euler steps for flow matching, and 10 stochastic Heun steps (19 network evaluations) for EDM, whose U-Net also has more attention layers. We therefore compare generators only within a family. Checkpoints are selected on 16 validation samples. All methods are our own implementations in one pipeline. \pending{The EDM and flow-matching U-Nets have 34.2\,M and 32.6\,M parameters, the UKAN regressor 21.1\,M. Each run uses one 64\,GB accelerator: a regressor trains in about 1.9 hours, an EDM generator in 2.4 and a flow-matching generator in 6.5, so cross-fitting adds about 7.5 accelerator-hours per lead. Sampling 32 members for one initialization takes about 65\,s.}

\subsection{Evaluation}
\label{sec:protocol}
All scores are computed inside the mainland-China land mask with $\cos(\text{latitude})$ weights. Probabilistic skill is measured by the fair CRPS~\cite{gneiting2007strictly,ferro2014fair}, which for an ensemble $\{x_j\}_{j=1}^{M}$ and observation $y$ is
\begin{equation}
\mathrm{CRPS}=\frac{1}{M}\sum_{j}|x_j-y|-\frac{1}{2M(M-1)}\sum_{j\neq k}|x_j-x_k|.
\end{equation}
Generators draw $K{=}8$ samples per forecast member. The \emph{initialization ensemble} pools the four members of a date ($M{=}32$) and is our main score; the \emph{member ensemble} ($M{=}8$) isolates downscaling uncertainty. Regressors, QM and raw forecasts are scored as four-member ensembles. EMOS issues a Gaussian, which we score in closed form. Calibration is summarized by the SSR, computed for all methods alike as the area-weighted mean per-pixel ensemble standard deviation over the RMSE of the ensemble mean. This simple form reads lower than the variance-based estimator of Fortin \etal~\cite{fortin2014spread}, so absolute values understate dispersion somewhat; we use it to compare methods. We also report that RMSE and the anomaly correlation (ACC) against a training-year climatology. Differences are paired: we resample the initialization dates (34 for validation, 68 for test) 1{,}000 times with replacement, keeping the four members of a date together, after averaging three-seed models over seeds, and report 95\% intervals.

\begin{table}[t]
\centering
\footnotesize
\setlength{\tabcolsep}{2.5pt}
\caption{\textbf{Positioning of \bench.} ``Obs.'' = observational target (vs.\ model-simulated); ``S2S'' = verified at subseasonal forecast leads; ``Paired'' = direct and RCM pathways available for the same initializations.}
\label{tab:compare}
\begin{tabular}{@{}lcccc@{}}
\toprule
 & Scale & Obs. & S2S & Paired \\
\midrule
CorrDiff (Taiwan)~\cite{mardani2025corrdiff} & 25$\to$2\,km & \ding{55} & \ding{55} & \ding{55} \\
Dyn.-generative~\cite{lopezgomez2025dynamical} & 45$\to$9\,km & \ding{55} & \ding{55} & RCM only \\
CORDEX-ML-Bench~\cite{rampal2026cordexmlbench} & GCM$\to$RCM & \ding{55} & \ding{55} & \ding{55} \\
ChaosBench~\cite{nathaniel2024chaosbench} & forecasting & -- & \ding{51} & \ding{55} \\
Pyrina \etal~\cite{pyrina2026joint} & 36$\to$2\,km & \ding{51} & \ding{51} & \ding{55} \\
\midrule
\bench (ours) & $\times$24 / $\times$2 & \ding{51} & \ding{51} & \ding{51} \\
\bottomrule
\end{tabular}
\end{table}

\paragraph{Relation to existing resources.} Kilometre-scale generative downscaling has mostly been developed to emulate a regional model, so the RCM output is the target, not a competing input (\cref{tab:compare}). S2S studies verify against observations but start from one source. To our knowledge, \bench is the first testbed in which the same initializations reach the same observational target by either route. \paragraph{Availability.} Core implementation code and year-split definitions are included as ancillary files with this preprint; trained models and the processed test years of \bench (both pathways and observations) will be released for evaluation use upon publication. Training data are available on application from the China Meteorological Administration (CMA S2S, CLDAS) and the National Climate Center (CWRF); with them, our scripts rebuild \bench in full.

%% file: fig/pathways.tex
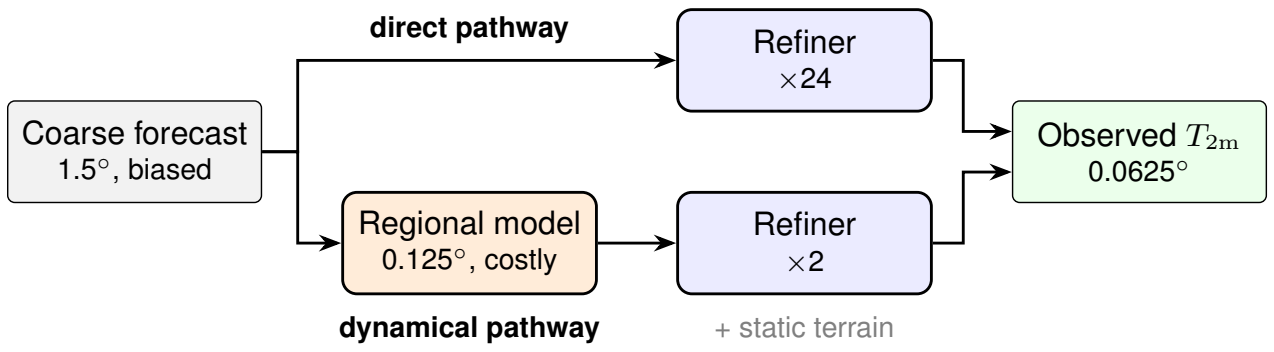
\begin{figure}[t]
\centering
\resizebox{\linewidth}{!}{%
\begin{tikzpicture}[
  font=\sffamily\small,
  data/.style={draw, rounded corners=2pt, fill=#1, minimum width=2.5cm, minimum height=1.0cm, align=center},
  data/.default={gray!10},
  proc/.style={draw, thick, rounded corners=4pt, fill=#1, minimum width=2.5cm, minimum height=1.0cm, align=center},
  proc/.default={blue!8},
  arr/.style={-{Stealth[length=2.2mm]}, thick}]
  \node[data] (s2s) at (0,0) {Coarse forecast\\[-1pt]\footnotesize 1.5$^\circ$, biased};
  \node[proc=orange!15] (rcm) at (3.3,-0.9) {Regional model\\[-1pt]\footnotesize 0.125$^\circ$, costly};
  \node[proc] (dl2) at (6.6,-0.9) {Refiner\\[-1pt]\footnotesize $\times$2};
  \node[proc] (dl1) at (6.6,0.9) {Refiner\\[-1pt]\footnotesize $\times$24};
  \node[data=green!8] (out) at (9.9,0) {Observed $T_{2\mathrm{m}}$\\[-1pt]\footnotesize 0.0625$^\circ$};
  \draw[arr] (s2s.east) -- ++(0.35,0) |- (dl1.west);
  \draw[arr] (s2s.east) -- ++(0.35,0) |- (rcm.west);
  \draw[arr] (rcm) -- (dl2);
  \draw[arr] (dl1.east) -- ++(0.3,0) |- ($(out.west)+(0,0.2)$);
  \draw[arr] (dl2.east) -- ++(0.3,0) |- ($(out.west)+(0,-0.2)$);
  \node[font=\sffamily\footnotesize\bfseries, anchor=south] at (3.3,0.95) {direct pathway};
  \node[font=\sffamily\footnotesize\bfseries, anchor=north] at (3.3,-1.5) {dynamical pathway};
  \node[font=\sffamily\footnotesize, gray, anchor=north] at (6.6,-1.5) {+ static terrain};
\end{tikzpicture}}
\caption{\textbf{Two routes to the same target.} A refiner can start from the coarse forecast ($\times$24) or from a regional-climate-model (RCM) downscaling of it ($\times$2). \bench provides both for the same initialization dates and scores them against the same observational analyses.}
\label{fig:pathways}
\end{figure}

%% file: sec/5_experiments.tex
\section{Experiments}
\label{sec:experiments}

Models were selected and all analyses developed on the validation year 2015; the test years 2016--2017 (68 initializations $\times$ 4 members) were scored once, after all models were frozen. The anchor-noise generator with $\alpha{=}1.5$ was chosen afterwards on the validation year and then scored on the test years once, for lead 1 only. We report the initialization ensemble ($K{=}8$ samples per member, 32 per date), means and standard deviations over three training seeds, and 95\% paired bootstrap intervals over initialization dates.

\subsection{Cross-fitting on held-out years}
\label{sec:exp_test}

\begin{table*}[t]
\centering
\footnotesize
\setlength{\tabcolsep}{5pt}
\caption{\textbf{Test years 2016--2017.} Fair CRPS ($^\circ$C) of the CorrDiff-style generator trained the usual way (E3), with cross-fitted anchors (+\method) and with anchor noise ($\alpha{=}1.5$), mean $\pm$ std over three seeds. Anchor noise was chosen on the validation year after the test evaluation and scored once, at lead 1 only (--: not evaluated). Also shown: paired difference +\method\,$-$\,E3 with 95\% interval; spread--skill ratio; and two references: the regression anchor (UKAN on CMA) and per-pixel EMOS on the RCM field, the strongest statistical baseline at short leads.}
\label{tab:test}
\begin{tabular}{@{}c ccc c cc cc@{}}
\toprule
Lead & E3 & +\method & +noise & $\Delta$ (+\method$-$E3) & SSR E3 & SSR +\method & UKAN & EMOS$^\text{CWRF}$ \\
\midrule
1 & \pending{1.256 $\pm$ .003} & \pending{1.158 $\pm$ .007} & \pending{\textbf{1.118 $\pm$ .023}} & \pending{$-0.098$ [$-0.103$, $-0.094$]} & \pending{0.26} & \pending{0.54} & \pending{1.403} & \pending{1.274} \\
2 & \pending{1.500 $\pm$ .012} & \pending{\textbf{1.475 $\pm$ .040}} & -- & \pending{$-0.025$ [$-0.040$, $-0.011$]} & \pending{0.45} & \pending{0.70} & \pending{1.710} & \pending{1.479} \\
3 & \pending{1.540 $\pm$ .061} & \pending{\textbf{1.483 $\pm$ .004}} & -- & \pending{$-0.058$ [$-0.074$, $-0.041$]} & \pending{0.77} & \pending{0.78} & \pending{1.745} & \pending{1.651} \\
4 & \pending{1.527 $\pm$ .038} & \pending{\textbf{1.524 $\pm$ .007}} & -- & \pending{$-0.003$ [$-0.006$, $-0.000$]} & \pending{0.74} & \pending{0.78} & \pending{1.768} & \pending{1.763} \\
5 & \pending{\textbf{1.505 $\pm$ .016}} & \pending{1.530 $\pm$ .037} & -- & \pending{$+0.025$ [$+0.016$, $+0.035$]} & \pending{0.76} & \pending{0.78} & \pending{1.731} & \pending{1.744} \\
6 & \pending{1.530 $\pm$ .011} & \pending{\textbf{1.501 $\pm$ .001}} & -- & \pending{$-0.029$ [$-0.041$, $-0.019$]} & \pending{0.69} & \pending{0.79} & \pending{1.732} & \pending{1.728} \\
\bottomrule
\end{tabular}
\end{table*}

\begin{figure}[t]
\centering
\includegraphics[width=\linewidth]{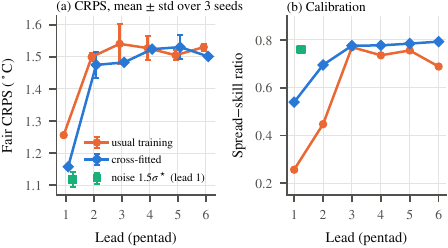}
\caption{\textbf{Test years, all leads.} Cross-fitted anchors (blue) give the largest gain where the anchor is most overfit (lead 1) and raise the spread--skill ratio at every lead; anchor noise (green, lead 1) goes further. Error bars: standard deviation over three seeds. \pending{Test years 2016--2017.}}
\label{fig:testleads}
\end{figure}

\Cref{tab:test} and \cref{fig:testleads} summarize the held-out result. \pending{At lead 1, where the anchor is most overfit, cross-fitting lowers the CRPS of the CorrDiff-style generator from 1.256 to 1.158\,$^\circ$C (8\%) and doubles its SSR, from 0.26 to 0.54. Anchor noise at $\alpha{=}1.5$ lowers it further, to 1.118\,$^\circ$C (11\%), and beats cross-fitting by 0.040 [0.031, 0.049]\,$^\circ$C. Both generators are far better than the regression anchor (1.403), which is sharp but badly under-dispersed, and than EMOS on the RCM field (1.274), the best statistical baseline. At longer leads the gain from cross-fitting is smaller: it helps at leads 2, 3 and 6, negligible at lead 4, and turns into a loss of 0.025\,$^\circ$C at lead 5. Against the statistical reference, the cross-fitted generator beats EMOS by 0.12--0.24\,$^\circ$C at leads 1 and 3--6 (all intervals exclude zero) and ties it at lead 2 ($-0.005$ [$-0.044$, $+0.034$]).}

\subsection{The collapse is driven by the anchor gap}
\label{sec:exp_mechanism}

\begin{figure}[t]
\centering
\includegraphics[width=\linewidth]{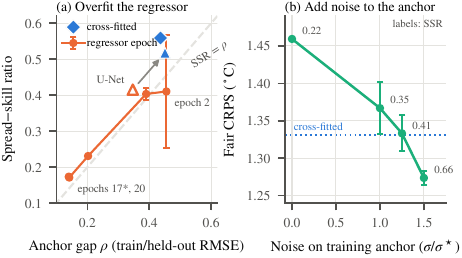}
\caption{\textbf{Spread follows the anchor gap.} (a) We retrain the regressor and use its checkpoints after 2 to 20 epochs as in-sample anchors for otherwise identical generators ($^*$: early-stopping point of this retrained regressor). Their spread--skill ratio tracks the anchor gap $\rho$ almost one to one; the cross-fitted anchor (diamond) lies above it. Triangles: a U-Net anchor, usual (open) and cross-fitted (filled), seed 0. (b) Adding noise of increasing strength to the in-sample anchor during training raises the spread and lowers the CRPS. Labels give the SSR; the dotted line is the cross-fitted generator. \pending{Lead 1, validation year; error bars over two (a) or two to three (b) seeds.}}
\label{fig:mechanism}
\end{figure}

If anchor collapse is the cause, the spread of the generator should be set by how much the regressor has memorized. We test this directly by retraining the lead-1 regressor and taking its checkpoints after 2, 5, 10, 17 (the early-stopping point) and 20 epochs as anchors. Each anchor trains an otherwise identical CorrDiff-style generator. \pending{As the regressor trains longer, its anchor gap falls from 0.46 to 0.14, and the generator's SSR falls with it, from about 0.41 to 0.17 (two seeds; \cref{fig:mechanism}a).} The relation is not specific to UKAN. \pending{A U-Net regressor overfits less ($\rho{=}0.35$, SSR 0.42); cross-fitting raises its gap to 0.45 and its SSR to 0.52, and lowers its CRPS by 0.041 [0.038, 0.045]\,$^\circ$C (triangles). With the usual training, the weaker U-Net regressor even yields the better generator (1.405 against 1.457\,$^\circ$C), consistent with its smaller gap; with cross-fitted anchors the stronger UKAN regressor wins (1.309 against 1.364; all seed 0). Choosing the regressor by its own held-out error can therefore mislead.}

The same sweep shows why cross-fitting is not the same as stopping the regressor early. \pending{An early checkpoint gives a wider ensemble but a worse anchor (RMSE 2.84 against 2.55\,$^\circ$C), and the best CRPS along the sweep is 1.461\,$^\circ$C. The cross-fitted generator combines the accurate anchor with the wide ensemble and reaches 1.331.} Adding noise to the in-sample anchor during training has a similar effect: \pending{as the noise grows from zero to 1.5 times the held-out error level, the SSR rises from 0.22 to 0.66 and the CRPS falls monotonically from 1.459 to 1.274\,$^\circ$C (\cref{fig:mechanism}b).}

\subsection{Cross-fitting or noise?}
\label{sec:exp_remedies}

\begin{table}[t]
\centering
\footnotesize
\setlength{\tabcolsep}{2.8pt}
\caption{\textbf{Two remedies across leads} (validation year). Fair CRPS of E3 trained on in-sample anchors, on cross-fitted anchors, and with anchor noise at $\alpha{=}1$ and $1.5$. Means over three seeds except $^\dagger$ (one seed). $\rho$: anchor gap, in-sample / cross-fitted.}
\label{tab:remedies}
\begin{tabular}{@{}c c cccc c@{}}
\toprule
Lead & $\rho$ & E3 & +\method & +noise$_{1}$ & +noise$_{1.5}$ & EMOS$^\text{CWRF}$ \\
\midrule
1 & \pending{0.20 / 0.44} & \pending{1.459} & \pending{1.331} & \pending{1.367} & \pending{\textbf{1.274}} & \pending{1.399} \\
2 & \pending{0.37 / 0.61} & \pending{1.693} & \pending{1.695} & \pending{\textbf{1.650}}$^\dagger$ & \pending{1.677}$^\dagger$ & \pending{1.636} \\
3 & \pending{0.73 / 0.70} & \pending{1.710} & \pending{\textbf{1.609}} & \pending{1.768}$^\dagger$ & \pending{1.664}$^\dagger$ & \pending{1.721} \\
4 & \pending{0.67 / 0.72} & \pending{1.725} & \pending{\textbf{1.689}} & \pending{1.722}$^\dagger$ & \pending{1.712}$^\dagger$ & \pending{1.761} \\
5 & \pending{0.69 / 0.74} & \pending{1.649} & \pending{1.699} & \pending{\textbf{1.627}}$^\dagger$ & \pending{1.698}$^\dagger$ & \pending{1.815} \\
6 & \pending{0.66 / 0.71} & \pending{1.764} & \pending{1.686} & \pending{1.714} & \pending{\textbf{1.682}}$^\dagger$ & \pending{1.822} \\
\bottomrule
\end{tabular}
\end{table}

\Cref{tab:remedies} compares the two remedies. \pending{Both help most at lead 1. Without tuning, cross-fitting beats noise at the level the diagnosis prescribes (1.331 against 1.367 at $\alpha{=}1$); tuned on the validation year, noise at $\alpha{=}1.5$ goes further (1.274), and this ranking carries over to the test years (\cref{tab:test}). At longer leads neither dominates: cross-fitting is best at leads 3 and 4, noise at leads 2, 5 and 6, and at lead 5 only the milder noise beats the usual training.} At leads 3--6 the in-sample anchor is only mildly overfit ($\rho\approx0.7$) and the gains no longer follow $\rho$; which remedy helps depends on details that one validation year cannot resolve. Two observations are nevertheless robust: both remedies widen the ensemble wherever $\rho$ is small, and neither is a substitute for a good anchor, since they correct the generator's belief about the anchor rather than the anchor itself. Both follow from the same diagnosis, $\rho$ telling when to act and $\sigma^\star$ how much noise to add. In practice, cross-fitting needs no tuning and keeps the real structure of anchor errors, whereas noise needs a choice of $\alpha$ but no regressor refits.

\paragraph{What it costs.} The remedies improve the predictive distribution, not necessarily its mean. \pending{On the test years, the ensemble-mean RMSE of the cross-fitted generator is 0.030\,$^\circ$C higher than that of E3 at lead 1 and 0.021 lower at lead 6; with anchor noise it is 0.028 lower at lead 1.} At long leads the ensemble mean of every generator is less accurate than the regressor alone, so users who need a single deterministic field should take the regressor's output. Cross-fitting costs $F{=}4$ extra regressor fits, about 7.5 accelerator-hours per lead here against 2.4 for the generator itself, and nothing at inference; anchor noise costs nothing extra.

\subsection{Physics or pixels?}
\label{sec:exp_rcm}

\begin{table}[t]
\centering
\footnotesize
\setlength{\tabcolsep}{2.4pt}
\caption{\textbf{Controlled comparison at lead 1} (validation year 2015, seed 0). Fair CRPS of the initialization and member ensembles, RMSE of the ensemble mean ($^\circ$C), ACC, and spread--skill ratio (SSR; 1 is calibrated). ``RCM'' marks methods that need CWRF at inference. Rows marked ``+\method'' differ from the row they extend only in the anchors used for training.}
\label{tab:lt1}
\resizebox{\linewidth}{!}{%
\begin{tabular}{@{}lc ccccc@{}}
\toprule
Method & RCM & CRPS$_\text{init}$ & CRPS$_\text{mem}$ & RMSE & ACC & SSR \\
\midrule
\multicolumn{7}{@{}l}{\emph{Raw and statistical}} \\
Interp.\ CMA & & 2.824 & 2.899 & 4.242 & 0.195 & -- \\
Interp.\ CWRF & \ding{51} & 1.788 & 2.077 & 2.949 & 0.527 & -- \\
QM (CMA)~\cite{wood2004hydrologic} & & 1.745 & 1.813 & 2.677 & 0.524 & 0.043 \\
QM (CWRF) & \ding{51} & 1.556 & 1.815 & 2.671 & 0.519 & 0.171 \\
EMOS (CMA)~\cite{gneiting2005emos} & & \pending{1.490} & \pending{1.490} & \pending{2.748} & \pending{0.516} & \pending{0.476} \\
EMOS (CWRF) & \ding{51} & \pending{1.399} & \pending{1.399} & \pending{2.698} & \pending{0.514} & \pending{0.476} \\
\midrule
\multicolumn{7}{@{}l}{\emph{Regression (UKAN rows are the anchors)}} \\
U-Net~\cite{ronneberger2015unet}, CMA & & 1.675 & 1.736 & 2.615 & 0.551 & 0.042 \\
SwinIR~\cite{liang2021swinir}, CMA & & 1.651 & 1.725 & 2.576 & 0.567 & 0.052 \\
U-Net, CWRF & \ding{51} & 1.533 & 1.719 & 2.547 & 0.579 & 0.127 \\
SwinIR, CWRF & \ding{51} & 1.530 & 1.715 & 2.553 & 0.576 & 0.124 \\
UKAN, CMA ($\bmu$) & & \pending{1.607} & \pending{1.675} & \pending{2.513} & \pending{0.594} & \pending{0.049} \\
UKAN, CWRF ($\bmu_z$) & \ding{51} & \pending{1.461} & \pending{1.648} & \pending{\textbf{2.436}} & \pending{\textbf{0.626}} & \pending{0.132} \\
\midrule
\multicolumn{7}{@{}l}{\emph{Flow matching}} \\
G1: $\mathbf a=\mathcal I(\bfx_T)$ & & \pending{1.636} & \pending{1.640} & \pending{2.868} & \pending{0.445} & \pending{0.208} \\
G-QM: $\mathbf a=$ QM & & \pending{1.566} & \pending{1.578} & \pending{2.659} & \pending{0.530} & \pending{0.176} \\
G2: $\mathbf a=\mathcal I(\bfz_T)$~\cite{lopezgomez2025dynamical} & \ding{51} & \pending{1.557} & \pending{1.625} & \pending{2.730} & \pending{0.495} & \pending{0.249} \\
G3: $\mathbf a=\bmu$~\cite{fotiadis2025afm} & & \pending{1.496} & \pending{1.507} & \pending{2.545} & \pending{0.580} & \pending{0.164} \\
\Gp: $\mathbf a=\bmu_z$ & \ding{51} & \pending{1.497} & \pending{1.559} & \pending{2.588} & \pending{0.560} & \pending{0.165} \\
G4: G3 + gated CWRF & \ding{51} & \pending{1.509} & \pending{1.522} & \pending{2.551} & \pending{0.577} & \pending{0.154} \\
\quad CWRF removed at test & & \pending{1.510} & \pending{1.523} & \pending{2.552} & \pending{0.577} & \pending{0.154} \\
G5: G3 + gated CWRF@1.5$^\circ$ & \ding{51} & \pending{1.509} & \pending{1.521} & \pending{2.550} & \pending{0.578} & \pending{0.154} \\
G3 + \method (ours) & & \pending{1.416} & \pending{1.421} & \pending{2.634} & \pending{0.541} & \pending{0.345} \\
\Gp + \method (ours) & \ding{51} & \pending{1.423} & \pending{1.464} & \pending{2.560} & \pending{0.573} & \pending{0.236} \\
\midrule
\multicolumn{7}{@{}l}{\emph{EDM}} \\
G2-EDM: $\mathbf a=\mathcal I(\bfz_T)$ & \ding{51} & \pending{1.471} & \pending{1.543} & \pending{2.738} & \pending{0.516} & \pending{0.437} \\
E3: $\mathbf a=\bmu$ (CorrDiff~\cite{mardani2025corrdiff}) & & \pending{1.457} & \pending{1.466} & \pending{2.552} & \pending{0.577} & \pending{0.214} \\
E3 + \method (ours) & & \pending{\textbf{1.309}} & \pending{\textbf{1.312}} & \pending{2.565} & \pending{0.572} & \pending{\textbf{0.559}} \\
\bottomrule
\end{tabular}}
\end{table}

An RCM is far more expensive to run than any refiner in \cref{tab:lt1}. Does it pay off? \pending{For regression it does at short leads. On the validation year, the RCM lowers the lead-1 CRPS of all three regressors, by 0.12--0.15\,$^\circ$C (\cref{tab:lt1}). On the test years, the regressor's CRPS at lead 1 is 1.287\,$^\circ$C on the RCM pathway against 1.403 on the direct one, but at lead 6 it is worse with the RCM (1.782 against 1.732). Statistical post-processing behaves the same way: EMOS gains from the RCM at leads 1--3 (1.274 against 1.322 at lead 1) and loses at leads 4--6 (1.728 against 1.683 at lead 6), and quantile mapping gains at leads 1--2 only. Plain interpolation of the RCM field is far better than interpolation of the coarse forecast at every lead, which is the case usually made for dynamical downscaling.}

Generators anchored on an interpolated or quantile-mapped field (G1, G-QM, G2) are as under-dispersed as G3 (SSR 0.18--0.25): they learn the mean correction themselves and memorize it alike. A learned anchor moves this memorization into the regressor, where it can be measured and undone. For generators the RCM does not pay off, and the collapse hides this. \pending{With the usual training, flow-matching generators on the two pathways are nearly tied on the test years at lead 1 (1.292 against 1.300), since both mostly reproduce their anchors. With cross-fitted anchors, the direct pathway pulls ahead, by 0.036 [0.013, 0.059]\,$^\circ$C at lead 1 and by 0.091 [0.054, 0.127] at lead 6. Among EDM generators, the CorrDiff-style E3 on the coarse forecast (1.256) beats the dynamical-generative G2-EDM on the RCM field (1.355) at lead 1, and does so by 0.38\,$^\circ$C at lead 6. The gated probe G4 nearly ignores the RCM: withholding it at test time changes the CRPS by 0.001\,$^\circ$C at lead 1 and 0.008 at lead 6.} A plausible reading is that the RCM contributes a better first guess and, through its four physics configurations, a wider ensemble; a generator trained on realistic anchor errors obtains both from the coarse forecast.

%% file: sec/6_conclusion.tex
\section{Conclusion}
\label{sec:conclusion}

A two-stage generator inherits the overconfidence of its first stage. If the regressor has memorized the training set, the generator is taught that the anchor needs almost no correction, and it keeps believing this on new data. The loss curve, the samples and the ensemble mean give no sign of it, but the spread--skill ratio does, and it follows the regressor's train-to-held-out error ratio across checkpoints and architectures. Training the generator on anchors with realistic errors, by cross-fitting or by noise, removes much of the collapse at no inference cost. \pending{On held-out years it at least doubled the spread--skill ratio of a CorrDiff-style generator at the first lead and lowered its CRPS by 8--11\%, with smaller gains at longer leads.} Once the collapse is removed, our generators gain nothing from the regional climate model at the leads we compared.

We expect the collapse wherever a strong regressor meets a small dataset. On a standard image super-resolution benchmark our regressor did not overfit ($\rho\approx0.95$); with a few hundred training fields, as in reforecast archives, it did. Before trusting a two-stage generator, it is worth comparing the regressor's errors on its training and held-out data.

\paragraph{Limitations.} \bench covers one region, variable, RCM and season. The remedies hurt at one of six leads, and cross-fitting closes only part of the anchor gap.

%% file: sec/X_suppl.tex
\clearpage
\maketitlesupplementary
\setcounter{section}{0}
\setcounter{table}{0}
\setcounter{figure}{0}
\renewcommand{\thesection}{S\arabic{section}}
\renewcommand{\thetable}{S\arabic{table}}
\renewcommand{\thefigure}{S\arabic{figure}}
\renewcommand{\theHsection}{S\arabic{section}}
\renewcommand{\theHtable}{S\arabic{table}}
\renewcommand{\theHfigure}{S\arabic{figure}}

This supplement gives implementation details (\cref{sec:s_impl}), the anchor gap at every lead (\cref{sec:s_gap}), full results on the validation and test years (\cref{sec:s_full}), further ablations (\cref{sec:s_abl}), notes on individual runs (\cref{sec:s_notes}) and a description of the enclosed code (\cref{sec:s_code}). Tables and figures in the main paper are referred to as Tables~1--5 and Figs.~1--5. Unless stated otherwise, scores are fair CRPS in $^\circ$C on the initialization ensemble (4 members $\times$ $K{=}8$ samples), and SSR is the simple form used in the main paper (mean per-pixel ensemble standard deviation over the RMSE of the ensemble mean).

\section{Implementation details}
\label{sec:s_impl}

\paragraph{Data.}
Each year contributes 136 records: 34 pentad initializations in the warm season (May--August) times 4 physical members (four lagged CMA members, or the four CWRF physics configurations). The four members of a date share one target, the CLDAS 2-m temperature on a $768{\times}768$ grid at $0.0625^\circ$. Training uses 2008--2014 (952 records), validation 2015 (136) and test 2016--2017 (272). Both pathways provide the same ten driver variables: 2-m temperature, precipitation, and temperature, zonal and meridional wind and specific humidity at 200 and 850\,hPa. A topography channel is added. CMA drivers are on a $32{\times}32$ grid ($1.5^\circ$, $\times 24$ upscaling), CWRF drivers on a $384{\times}384$ grid ($0.125^\circ$, $\times 2$). Inputs are z-scored per channel with training-year statistics inside the land mask. All spatial means use $\cos$-latitude weights over land. The ACC uses a per-date training-year climatology, smoothed over $\pm 2$ neighbouring dates.

\paragraph{Models.}
\Cref{tab:s_nets} summarizes the networks. All regressors share one training script: Adam, a two-epoch warm-up followed by cosine decay, batch 4, up to 80 epochs with early stopping (patience 15) on the validation MAE, gradient clipping at 1.0, and an area-weighted $L_1$ loss in physical units. The UKAN regressor predicts the residual from the interpolated 2-m temperature and receives full-resolution topography. Generators are trained for 7{,}000 updates with AdamW ($10^{-4}$), 350 warm-up steps, cosine decay, EMA 0.999, gradient clipping 1.0 and random $384{\times}384$ crops with at least 10\% land; validation uses full fields. The EDM generator (E3) is conditioned on 15 channels (the ten upsampled drivers, the normalized anchor, topography, latitude, longitude and the land mask) and learns the standardized residual $\bfy - \bmu$. The best checkpoint is chosen by fair CRPS on 16 validation samples ($K{=}4$, fixed noise seed). Flow generators use a conditional optimal-transport path and the same U-Net layout. This separation of multi-scale spatial backbones from explicit residual or artifact modeling, evaluated under unified realistic benchmarks, also parallels architectural and benchmarking practices in pixel-level image forensics~\cite{zhu2025mesoscopic,zhu2026can,ma2024imdl,du2026forensichub,zhu2026revisiting}.

\begin{table}[t]
\centering
\footnotesize
\setlength{\tabcolsep}{3.5pt}
\caption{\textbf{Networks and budgets} (lead 1). Wall-clock times on one 64\,GB accelerator (\cref{sec:methods_compared}), of which the generators use about 18\,GB.}
\label{tab:s_nets}
\begin{tabular}{@{}l r l l@{}}
\toprule
Model & Params & Budget & Time \\
\midrule
UKAN regressor & 21.1\,M & ${\le}80$ ep., stop at 17 & 1.9\,h \\
U-Net regressor & 31.1\,M & ${\le}80$ ep. & -- \\
SwinIR (CMA / CWRF) & 4.9 / 116.7\,M & ${\le}80$ ep., lr $2{\times}10^{-4}$ & -- \\
E3 (EDM, Heun 10) & 34.2\,M & 7000 upd., $4{\times}2$ & 2.4\,h \\
Flow G1--G5 (Euler 10) & 32.6\,M & 7000 upd., $8{\times}1$ & 6.5\,h \\
EMOS & 4/pixel & 600 Adam steps & -- \\
\bottomrule
\end{tabular}
\end{table}

\paragraph{Sampling and evaluation.}
E3 uses the EDM Heun sampler with 10 steps (19 network evaluations), $S_{\text{churn}}{=}40$, $S_{\text{noise}}{=}1$ and $\rho{=}7$; flow models use 10 explicit Euler steps. Each forecast member receives $K{=}8$ samples; one initialization date (four members) takes about 65\,s for E3 at full resolution. EMOS is scored with the closed-form Gaussian CRPS. Dates are resampled 1{,}000 times for the paired bootstrap, with members and methods kept together. The variance-based SSR of Fortin \etal is 2--8\% higher than our simple form for the initialization ensemble and 9--17\% higher for the member ensemble (leads 1 and 6, validation), with no change in the ranking of methods.

\paragraph{Cross-fitted anchors.}
The training years are split into four blocks: 2008--09, 2010--11, 2012--13 and 2014. For each block, the regressor is retrained on the other years with the recipe and stopping rule of the full-fit regressor, and predicts the held-out block. Every training record is then replaced by its out-of-fold prediction (all 952 records are filled). Validation and test records keep the anchor of the full-fit regressor, so inference is unchanged. Normalization constants are those of the full-fit model, computed once from all training years. Each refit costs about as much as the full-fit regressor (1.9\,h at lead 1), so the four refits cost about three times the training of E3 (2.4\,h).

\paragraph{Anchor noise.}
The noise level is a single scalar per lead, $\sigma = \alpha\sigma^\star$ with $\sigma^\star = \sqrt{\sigma_{\text{out}}^2 - \sigma_{\text{in}}^2}$, where $\sigma_{\text{in}}$ and $\sigma_{\text{out}}$ are the area-weighted anchor RMSEs over all training and validation records. At lead 1, $\sigma_{\text{in}}{=}0.49$, $\sigma_{\text{out}}{=}2.52$ and $\sigma^\star{=}2.47\,^\circ$C. The noise field is white noise smoothed with a separable Gaussian whose length is the lag at which the median residual autocorrelation falls to $1/e$ (30 pixels at lead 1), then re-centred and rescaled to standard deviation $\sigma$ over land. A new field is drawn for every training sample; validation and test use the clean anchor.

\section{Anchor gap at every lead}
\label{sec:s_gap}

\begin{figure}[t]
\centering
\includegraphics[width=0.80\columnwidth]{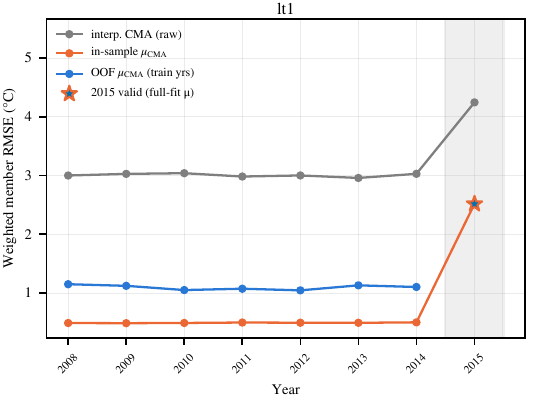}
\caption{\textbf{Anchor error by year, lead 1.} Member RMSE of the in-sample (orange) and out-of-fold (blue) UKAN anchor on each training year, and of the full-fit anchor on the validation year 2015 (star, shaded). Grey: interpolated coarse forecast.}
\label{fig:s_year}
\end{figure}

\Cref{tab:s_gap} lists $\rho$ for the in-sample and cross-fitted UKAN anchors (CMA pathway). Both numerator and denominator are member RMSEs: each of the four members is scored separately against the shared target and the squared errors are pooled. The denominator always uses the full-fit anchor on the validation year. \Cref{fig:s_year} shows where the gap at lead 1 comes from: the in-sample anchor is almost equally accurate in every training year, the out-of-fold anchor is about twice as wrong, and both are far from the error on the unseen year. Cross-fitting therefore narrows the gap but does not close it.

\begin{table}[t]
\centering
\footnotesize
\setlength{\tabcolsep}{4.5pt}
\caption{\textbf{Anchor gap $\rho$} (validation year as the unseen year).}
\label{tab:s_gap}
\begin{tabular}{@{}l cccccc@{}}
\toprule
Lead & 1 & 2 & 3 & 4 & 5 & 6 \\
\midrule
In-sample & 0.20 & 0.37 & 0.73 & 0.67 & 0.69 & 0.66 \\
Cross-fitted & 0.44 & 0.61 & 0.70 & 0.72 & 0.74 & 0.71 \\
\bottomrule
\end{tabular}
\end{table}

\section{Full results}
\label{sec:s_full}

\Cref{tab:s_all} extends \cref{tab:test,tab:remedies} with the RMSE of the ensemble mean, SSR and ACC. Cross-fitting raises the spread at every lead. Its effect on the ensemble mean is mixed: on the test years the ensemble-mean RMSE of the cross-fitted generator is higher than that of E3 at leads 1, 2, 4 and 5 (by $0.01$--$0.10\,^\circ$C) and lower at leads 3 and 6, so the gain comes from the spread (\cref{sec:exp_remedies}). On the member ensemble ($K{=}8$ per member), the paired test differences (cross-fitting $-$ E3) at leads 1--6 are $-0.103$, $-0.037$, $-0.056$, $-0.005$, $+0.024$ and $-0.033\,^\circ$C, with the same signs as in \cref{tab:test} and all 95\% intervals excluding zero. \Cref{tab:s_base} lists all statistical and regression baselines on the test years.

\begin{table*}[t]
\centering
\footnotesize
\setlength{\tabcolsep}{5pt}
\caption{\textbf{All leads, validation year 2015 (top) and test years 2016--2017 (bottom).} E3 trained on in-sample anchors and with cross-fitted anchors. CRPS and RMSE: mean $\pm$ std over $n$ seeds; SSR and ACC: seed means. Values are recomputed from unrounded per-seed scores and differ from \cref{tab:test,tab:remedies} by at most $0.001\,^\circ$C.}
\label{tab:s_all}
\begin{tabular}{@{}c ccccc ccccc@{}}
\toprule
 & \multicolumn{5}{c}{E3} & \multicolumn{5}{c}{E3 + cross-fitting} \\
\cmidrule(lr){2-6}\cmidrule(l){7-11}
Lead & CRPS & RMSE & SSR & ACC & $n$ & CRPS & RMSE & SSR & ACC & $n$ \\
\midrule
\multicolumn{11}{@{}l}{\emph{Validation year 2015}} \\
1 & $1.459 \pm 0.003$ & $2.57 \pm 0.02$ & 0.22 & 0.57 & 3 & $1.331 \pm 0.019$ & $2.58 \pm 0.01$ & 0.49 & 0.57 & 3 \\
2 & $1.693 \pm 0.026$ & $2.98 \pm 0.04$ & 0.40 & 0.30 & 3 & $1.695 \pm 0.067$ & $3.13 \pm 0.09$ & 0.61 & 0.21 & 3 \\
3 & $1.710 \pm 0.099$ & $3.15 \pm 0.14$ & 0.70 & 0.09 & 3 & $1.609 \pm 0.012$ & $2.99 \pm 0.02$ & 0.72 & 0.20 & 3 \\
4 & $1.725 \pm 0.023$ & $3.16 \pm 0.03$ & 0.62 & 0.05 & 2 & $1.689 \pm 0.006$ & $3.13 \pm 0.01$ & 0.70 & 0.08 & 3 \\
5 & $1.648 \pm 0.030$ & $3.05 \pm 0.04$ & 0.69 & 0.07 & 3 & $1.699 \pm 0.061$ & $3.13 \pm 0.09$ & 0.71 & $-0.00$ & 3 \\
6 & $1.764 \pm 0.032$ & $3.22 \pm 0.05$ & 0.60 & $-0.15$ & 3 & $1.686 \pm 0.024$ & $3.14 \pm 0.04$ & 0.71 & $-0.08$ & 3 \\
\midrule
\multicolumn{11}{@{}l}{\emph{Test years 2016--2017}} \\
1 & $1.256 \pm 0.003$ & $2.19 \pm 0.02$ & 0.26 & 0.63 & 3 & $1.158 \pm 0.007$ & $2.22 \pm 0.02$ & 0.54 & 0.62 & 3 \\
2 & $1.499 \pm 0.012$ & $2.65 \pm 0.02$ & 0.45 & 0.36 & 3 & $1.475 \pm 0.040$ & $2.74 \pm 0.05$ & 0.70 & 0.32 & 3 \\
3 & $1.540 \pm 0.061$ & $2.85 \pm 0.09$ & 0.77 & 0.21 & 3 & $1.483 \pm 0.004$ & $2.75 \pm 0.01$ & 0.78 & 0.26 & 3 \\
4 & $1.527 \pm 0.038$ & $2.81 \pm 0.05$ & 0.74 & 0.12 & 3 & $1.524 \pm 0.007$ & $2.82 \pm 0.01$ & 0.78 & 0.11 & 3 \\
5 & $1.505 \pm 0.015$ & $2.78 \pm 0.02$ & 0.76 & 0.10 & 3 & $1.530 \pm 0.037$ & $2.83 \pm 0.06$ & 0.78 & 0.08 & 3 \\
6 & $1.530 \pm 0.011$ & $2.82 \pm 0.03$ & 0.69 & 0.03 & 3 & $1.501 \pm 0.001$ & $2.80 \pm 0.01$ & 0.79 & 0.03 & 3 \\
\bottomrule
\end{tabular}
\end{table*}

\begin{figure*}[t]
\centering
\includegraphics[width=0.92\textwidth]{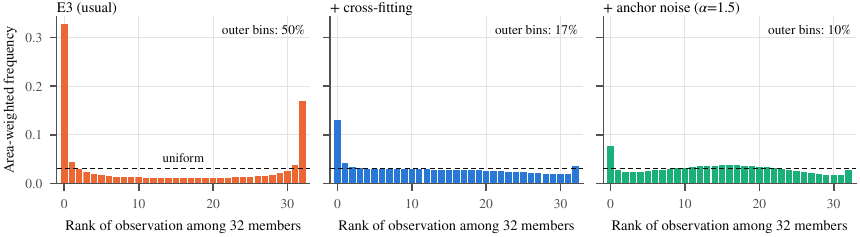}
\caption{\textbf{Rank histograms}, lead 1, validation year 2015, initialization ensemble (32 members), area-weighted over land. Dashed: the uniform frequency $1/33$. Seed 0.}
\label{fig:s_rank}
\end{figure*}

\begin{table}[t]
\centering
\footnotesize
\setlength{\tabcolsep}{3.0pt}
\caption{\textbf{Baselines on the test years}, CRPS by lead. Deterministic methods are scored as the four-member ensemble, EMOS with the closed-form Gaussian CRPS. n/a: UKAN-CWRF checkpoints that failed the data audit (\cref{sec:s_notes}).}
\label{tab:s_base}
\begin{tabular}{@{}ll cccccc@{}}
\toprule
Method & Input & 1 & 2 & 3 & 4 & 5 & 6 \\
\midrule
Interp. & CMA & 2.676 & 2.877 & 2.851 & 2.740 & 2.661 & 2.642 \\
QM & CMA & 1.528 & 1.769 & 1.809 & 1.744 & 1.631 & 1.584 \\
EMOS & CMA & 1.322 & 1.577 & 1.686 & 1.754 & 1.706 & 1.683 \\
UKAN & CMA & 1.403 & 1.710 & 1.745 & 1.768 & 1.731 & 1.732 \\
\midrule
Interp. & CWRF & 1.721 & 1.884 & 2.051 & 2.157 & 2.175 & 2.202 \\
QM & CWRF & 1.401 & 1.630 & 1.809 & 1.909 & 1.847 & 1.802 \\
EMOS & CWRF & 1.274 & 1.479 & 1.651 & 1.763 & 1.744 & 1.728 \\
UKAN & CWRF & 1.287 & n/a & n/a & 1.928 & n/a & 1.782 \\
\bottomrule
\end{tabular}
\end{table}

\paragraph{Calibration.}
\Cref{fig:s_rank} shows rank histograms at lead 1 on the validation year. With the usual training, half of the observations fall outside the 32-member ensemble. Cross-fitting reduces this to 17\% and anchor noise to 10\%, against 6\% for a calibrated ensemble.

\begin{figure*}[t]
\centering
\includegraphics[width=0.90\textwidth]{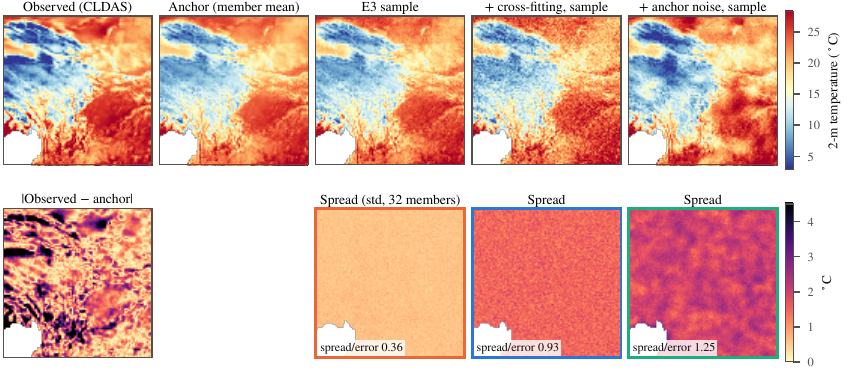}
\caption{\textbf{Tibetan Plateau, median-error validation date, lead 1} ($94.5$--$110.4^\circ$E, $24.6$--$40.5^\circ$N). Top: observation, anchor and one sample from each generator. Bottom: absolute anchor error and ensemble standard deviation (32 members) on the same colour scale; the ratio of their means over land is printed in each panel. Frame colours as in \cref{fig:s_rank}.}
\label{fig:s_tibet}
\end{figure*}

\paragraph{A typical date.}
\Cref{fig:s_tibet} shows the Tibetan Plateau on the validation date whose anchor RMSE is the median of 2015. The anchor misses the observation by several degrees over much of the plateau. The usual generator adds a nearly uniform spread of about a third of that error; cross-fitting raises the spread to the size of the error, and anchor noise to slightly more, with spatial structure at the noise correlation length.

\begin{figure}[!t]
\centering
\includegraphics[width=0.68\columnwidth]{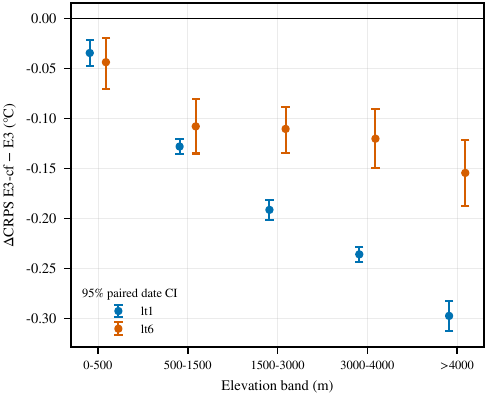}
\caption{\textbf{CRPS difference by elevation band}, cross-fitting $-$ E3, validation year 2015, with 95\% paired bootstrap intervals over dates. Blue: lead 1; orange: lead 6.}
\label{fig:s_elev}
\end{figure}

\paragraph{Complex terrain.}
The gain from cross-fitting grows with elevation (\cref{fig:s_elev}), where the anchor errors are largest.

\section{Further ablations}
\label{sec:s_abl}

\paragraph{Noise strength.}
\Cref{tab:s_noise} gives the full sweep of the noise scale $\alpha$ on the validation year. A first scan used a smaller micro-batch ($2{\times}4$, seed 0); the main recipe ($4{\times}2$) was then run at the values shown in \cref{fig:mechanism}b. Both recipes favour $\alpha{=}1.5$. The single-seed scan rises between $\alpha{=}0.75$ and 1, so close values should not be ranked; the three-seed main recipe decreases monotonically.

\begin{table}[t]
\centering
\footnotesize
\setlength{\tabcolsep}{4.0pt}
\caption{\textbf{Anchor-noise sweep}, E3, lead 1, validation year. $n$: seeds.}
\label{tab:s_noise}
\begin{tabular}{@{}l c ccc c@{}}
\toprule
Recipe & $\alpha$ & CRPS & RMSE & SSR & $n$ \\
\midrule
Scan ($2{\times}4$) & 0 & 1.458 & 2.55 & 0.21 & 1 \\
Scan ($2{\times}4$) & 0.25 & 1.447 & 2.56 & 0.23 & 1 \\
Scan ($2{\times}4$) & 0.5 & 1.434 & 2.56 & 0.25 & 1 \\
Scan ($2{\times}4$) & 0.75 & 1.415 & 2.55 & 0.27 & 1 \\
Scan ($2{\times}4$) & 1 & 1.450 & 2.61 & 0.27 & 1 \\
Scan ($2{\times}4$) & 1.5 & 1.257 & 2.47 & 0.64 & 1 \\
Scan ($2{\times}4$) & 2 & 1.283 & 2.55 & 0.80 & 1 \\
\midrule
Main ($4{\times}2$) & 0 & $1.459 \pm 0.003$ & -- & 0.22 & 3 \\
Main ($4{\times}2$) & 1 & $1.367 \pm 0.035$ & -- & 0.35 & 3 \\
Main ($4{\times}2$) & 1.25 & $1.333 \pm 0.024$ & -- & 0.41 & 2 \\
Main ($4{\times}2$) & 1.5 & $1.274 \pm 0.009$ & -- & 0.66 & 3 \\
\bottomrule
\end{tabular}
\end{table}

\paragraph{Other variants.}
\Cref{tab:s_variants} collects single-seed runs on the validation year. Adding noise on top of cross-fitted anchors gains at most $0.003\,^\circ$C over cross-fitting alone (seed 0: 1.309), so the two remedies are not additive. For the flow generator G3, noise does not help at lead 1 (G3: 1.496; G3 + cross-fitting: 1.416) but does at lead 6 (G3: 1.748; G3 + cross-fitting: 1.794). On the CWRF anchor, both remedies improve the EDM generator, cross-fitting more than noise. On the U-Net anchor, cross-fitting lowers the CRPS by $0.041$ [$0.038$, $0.045$]\,$^\circ$C (\cref{sec:exp_mechanism}).

\begin{table}[!t]
\centering
\footnotesize
\setlength{\tabcolsep}{3.5pt}
\caption{\textbf{Further variants}, validation year, seed 0.}
\label{tab:s_variants}
\begin{tabular}{@{}l c ccc@{}}
\toprule
Variant & Lead & CRPS & RMSE & SSR \\
\midrule
Cross-fitting + noise, $\alpha{=}1$ ($2{\times}4$) & 1 & 1.314 & 2.57 & 0.55 \\
Cross-fitting + noise, $\alpha{=}1.5$ ($2{\times}4$) & 1 & 1.306 & 2.57 & 0.58 \\
G3 (flow) + noise, $\alpha{=}1.5$ & 1 & 1.518 & 2.74 & 0.26 \\
G3 (flow) + noise, $\alpha{=}1.5$ & 6 & 1.649 & 3.03 & 0.59 \\
EDM on $\bmu_{\text{CWRF}}$, in-sample & 1 & 1.426 & 2.54 & 0.24 \\
EDM on $\bmu_{\text{CWRF}}$, cross-fitted & 1 & 1.331 & 2.50 & 0.37 \\
EDM on $\bmu_{\text{CWRF}}$, noise & 1 & 1.365 & 2.53 & 0.34 \\
E3 on U-Net anchor, in-sample & 1 & 1.405 & 2.67 & 0.42 \\
E3 on U-Net anchor, cross-fitted & 1 & 1.364 & 2.66 & 0.52 \\
\bottomrule
\end{tabular}
\end{table}

\paragraph{Regressor checkpoints.}
\Cref{tab:s_ckpt} gives the values behind \cref{fig:mechanism}a. The SSR at epoch 2 differs between seeds (0.52 and 0.30); at all later checkpoints the two seeds agree to within 0.03.

\begin{table}[!t]
\centering
\footnotesize
\setlength{\tabcolsep}{4.0pt}
\caption{\textbf{Regressor checkpoint sweep} (\cref{fig:mechanism}a), lead 1, validation year.}
\label{tab:s_ckpt}
\begin{tabular}{@{}l c cc cc@{}}
\toprule
 & & \multicolumn{2}{c}{Seed 0} & \multicolumn{2}{c}{Seed 1} \\
\cmidrule(lr){3-4}\cmidrule(l){5-6}
Epoch & $\rho$ & CRPS & SSR & CRPS & SSR \\
\midrule
2 & 0.46 & 1.498 & 0.52 & 1.494 & 0.30 \\
5 & 0.39 & 1.464 & 0.41 & 1.459 & 0.39 \\
10 & 0.20 & 1.508 & 0.23 & 1.505 & 0.23 \\
17 (early stop) & 0.14 & 1.501 & 0.17 & 1.507 & 0.17 \\
20 & 0.14 & 1.540 & 0.17 & 1.535 & 0.17 \\
\bottomrule
\end{tabular}
\end{table}

\section{Notes on individual runs}
\label{sec:s_notes}

\paragraph{Seeds.}
All E3 and cross-fitted E3 entries in \cref{tab:test,tab:remedies} use three seeds, except E3 at lead 4 on the validation year (two seeds). Other runs use the seeds stated. Statistical baselines are deterministic.

\paragraph{UKAN-CWRF at leads 2, 3 and 5.}
After the processed CWRF inputs were restored from a backup, the stored normalization statistics of these checkpoints no longer match the inputs. We do not refit frozen models, so they are reported as n/a; leads 1, 4 and 6 pass the audit.

\paragraph{Cross-fitted E3, lead 1, seed 0.}
Its checkpoint was overwritten by an ablation after validation scoring, so the test scores in \cref{tab:test} use a retrain with the same recipe and seed (validation CRPS 1.360 against 1.309). Validation entries (\cref{tab:remedies}, \cref{fig:mechanism}a) use the original model's stored predictions.

\paragraph{E3 on the U-Net anchor.}
Interrupted by a hardware fault, it resumed from step 875 with the same schedule and a re-initialized EMA; the selected checkpoint is at step 1750.

\section{Code}
\label{sec:s_code}

The ancillary directory \texttt{anc/} contains the core of our implementation: the $\rho$ and $\sigma^\star$ diagnostics, cross-fitted anchors, anchor noise, the residual EDM and flow-matching steps and samplers, the metrics and bootstrap, configurations, unit tests and the year split. A CPU-only toy example reproduces the effect in seconds: the generator's SSR equals $\rho$ for an in-sample anchor (0.15) and rises with it for a cross-fitted one (0.98). Data and checkpoints follow upon publication.

%% file: main.bbl
\begin{thebibliography}{60}
\providecommand{\natexlab}[1]{#1}
\providecommand{\url}[1]{\texttt{#1}}
\expandafter\ifx\csname urlstyle\endcsname\relax
  \providecommand{\doi}[1]{doi: #1}\else
  \providecommand{\doi}{doi: \begingroup \urlstyle{rm}\Url}\fi

\bibitem[Aich et~al.(2026)Aich, Hess, Pan, et~al.]{aich2026conditional}
M. Aich, P. Hess, B. Pan, et~al.
\newblock Conditional diffusion models for downscaling and bias correction of
  earth system model precipitation.
\newblock \emph{Geoscientific Model Development}, 19\penalty0 (4):\penalty0
  1791--1808, 2026.

\bibitem[Bengio et~al.(2015)Bengio, Vinyals, Jaitly, and
  Shazeer]{bengio2015scheduled}
Samy Bengio, Oriol Vinyals, Navdeep Jaitly, and Noam Shazeer.
\newblock Scheduled sampling for sequence prediction with recurrent neural
  networks.
\newblock In \emph{Advances in Neural Information Processing Systems
  (NeurIPS)}, 2015.

\bibitem[Cannon et~al.(2015)Cannon, Sobie, and Murdock]{cannon2015qdm}
Alex~J. Cannon, Stephen~R. Sobie, and Trevor~Q. Murdock.
\newblock Bias correction of {GCM} precipitation by quantile mapping: How well
  do methods preserve changes in quantiles and extremes?
\newblock \emph{Journal of Climate}, 28\penalty0 (17):\penalty0 6938--6959,
  2015.

\bibitem[Chernozhukov et~al.(2018)Chernozhukov, Chetverikov, Demirer, Duflo,
  Hansen, Newey, and Robins]{chernozhukov2018double}
Victor Chernozhukov, Denis Chetverikov, Mert Demirer, Esther Duflo, Christian
  Hansen, Whitney Newey, and James Robins.
\newblock Double/debiased machine learning for treatment and structural
  parameters.
\newblock \emph{The Econometrics Journal}, 21\penalty0 (1):\penalty0 C1--C68,
  2018.

\bibitem[Couairon et~al.(2024)Couairon, Singh, Charantonis, Lessig, and
  Monteleoni]{couairon2024archesweather}
Guillaume Couairon, Renu Singh, Anastase Charantonis, Christian Lessig, and
  Claire Monteleoni.
\newblock {ArchesWeather} \& {ArchesWeatherGen}: A deterministic and generative
  model for efficient {ML} weather forecasting.
\newblock \emph{arXiv preprint arXiv:2412.12971}, 2024.

\bibitem[Ding et~al.(2024)Ding, Zhi, Lyu, et~al.]{ding2024unrnet}
Shuyan Ding, Xiefei Zhi, Yang Lyu, et~al.
\newblock Deep learning for daily 2-m temperature downscaling.
\newblock \emph{Earth and Space Science}, 11\penalty0 (2):\penalty0
  e2023EA003227, 2024.

\bibitem[Du et~al.(2026)Du, Zhu, Ma, Qu, Feng, Yang, Pun, Zhou,
  et~al.]{du2026forensichub}
Bo Du, Xuekang Zhu, Xiaochen Ma, Chenfan Qu, Kaiwen Feng, Zhe Yang, Chi-Man
  Pun, Ji-Zhe Zhou, et~al.
\newblock {ForensicHub}: A unified benchmark \& codebase for all-domain fake
  image detection and localization.
\newblock \emph{Advances in Neural Information Processing Systems}, 38, 2026.

\bibitem[Ferro(2014)]{ferro2014fair}
Christopher A.~T. Ferro.
\newblock Fair scores for ensemble forecasts.
\newblock \emph{Quarterly Journal of the Royal Meteorological Society},
  140\penalty0 (683):\penalty0 1917--1923, 2014.

\bibitem[Fortin et~al.(2014)Fortin, Abaza, Anctil, and
  Turcotte]{fortin2014spread}
V. Fortin, M. Abaza, F. Anctil, and R. Turcotte.
\newblock Why should ensemble spread match the {RMSE} of the ensemble mean?
\newblock \emph{Journal of Hydrometeorology}, 15\penalty0 (4):\penalty0
  1708--1713, 2014.

\bibitem[Fotiadis et~al.(2025)Fotiadis, Brenowitz, Geffner, Cohen, Pritchard,
  Vahdat, and Mardani]{fotiadis2025afm}
Stathi Fotiadis, Noah~D. Brenowitz, Tomas Geffner, Yair Cohen, Michael
  Pritchard, Arash Vahdat, and Morteza Mardani.
\newblock Adaptive flow matching for resolving small-scale physics.
\newblock In \emph{ICML}, pages 17489--17521, 2025.

\bibitem[Giorgi(2019)]{giorgi2019thirty}
Filippo Giorgi.
\newblock Thirty years of regional climate modeling: Where are we and where are
  we going next?
\newblock \emph{Journal of Geophysical Research: Atmospheres}, 124\penalty0
  (11):\penalty0 5696--5723, 2019.

\bibitem[Gneiting and Raftery(2007)]{gneiting2007strictly}
Tilmann Gneiting and Adrian~E. Raftery.
\newblock Strictly proper scoring rules, prediction, and estimation.
\newblock \emph{Journal of the American Statistical Association}, 102\penalty0
  (477):\penalty0 359--378, 2007.

\bibitem[Gneiting et~al.(2005)Gneiting, Raftery, Westveld, and
  Goldman]{gneiting2005emos}
Tilmann Gneiting, Adrian~E. Raftery, Anton~H. Westveld, and Tom Goldman.
\newblock Calibrated probabilistic forecasting using ensemble model output
  statistics and minimum {CRPS} estimation.
\newblock \emph{Monthly Weather Review}, 133\penalty0 (5):\penalty0 1098--1118,
  2005.

\bibitem[Han et~al.(2021)Han, Chen, Chen, et~al.]{han2021deep}
Lei Han, Mingxuan Chen, Kangkai Chen, et~al.
\newblock A deep learning method for bias correction of {ECMWF} 24--240 h
  forecasts.
\newblock \emph{Advances in Atmospheric Sciences}, 38\penalty0 (9):\penalty0
  1444--1459, 2021.

\bibitem[Ho et~al.(2022)Ho, Saharia, Chan, Fleet, Norouzi, and
  Salimans]{ho2022cascaded}
Jonathan Ho, Chitwan Saharia, William Chan, David~J. Fleet, Mohammad Norouzi,
  and Tim Salimans.
\newblock Cascaded diffusion models for high fidelity image generation.
\newblock \emph{Journal of Machine Learning Research}, 23\penalty0
  (47):\penalty0 1--33, 2022.

\bibitem[Karras et~al.(2022)Karras, Aittala, Aila, and Laine]{karras2022edm}
Tero Karras, Miika Aittala, Timo Aila, and Samuli Laine.
\newblock Elucidating the design space of diffusion-based generative models.
\newblock In \emph{NeurIPS}, 2022.

\bibitem[Kim et~al.(2026)Kim, Soma, and Dean]{kim2026rematch}
Yujin Kim, Nidhi Soma, and Sarah Dean.
\newblock Mind the residual gap: Probabilistic downscaling under real-world
  bias.
\newblock \emph{arXiv preprint arXiv:2606.30821}, 2026.

\bibitem[Li et~al.(2025)Li, Liu, Li, et~al.]{li2025ukan}
Chenxin Li, Xinyu Liu, Wuyang Li, et~al.
\newblock {U-KAN} makes strong backbone for medical image segmentation and
  generation.
\newblock In \emph{AAAI}, pages 4652--4660, 2025.

\bibitem[Liang et~al.(2021)Liang, Cao, Sun, Zhang, Van~Gool, and
  Timofte]{liang2021swinir}
Jingyun Liang, Jiezhang Cao, Guolei Sun, Kai Zhang, Luc Van~Gool, and Radu
  Timofte.
\newblock {SwinIR}: Image restoration using {Swin Transformer}.
\newblock In \emph{ICCV Workshops}, pages 1833--1844, 2021.

\bibitem[Liang et~al.(2012)Liang, Xu, Yuan, et~al.]{liang2012cwrf}
Xin-Zhong Liang, Min Xu, Xing Yuan, et~al.
\newblock Regional climate--weather research and forecasting model.
\newblock \emph{Bulletin of the American Meteorological Society}, 93\penalty0
  (9):\penalty0 1363--1387, 2012.

\bibitem[Liang et~al.(2019)Liang, Sun, Zheng, Dai, Xu, Choi, Ling, Qiao, Kong,
  Bi, Song, and Wang]{liang2019cwrfchina}
Xin-Zhong Liang, Chao Sun, Xiaohui Zheng, Yongjiu Dai, Min Xu, Hyun~I. Choi,
  Tiejun Ling, Fengxue Qiao, Xianghui Kong, Xunqiang Bi, Lianchun Song, and
  Fang Wang.
\newblock {CWRF} performance at downscaling {China} climate characteristics.
\newblock \emph{Climate Dynamics}, 52\penalty0 (3--4):\penalty0 2159--2184,
  2019.

\bibitem[Lin et~al.(2024)Lin, He, Chen, Lyu, Dai, Yu, Ouyang, Qiao, and
  Dong]{lin2024diffbir}
Xinqi Lin, Jingwen He, Ziyan Chen, Zhaoyang Lyu, Bo Dai, Fanghua Yu, Wanli
  Ouyang, Yu Qiao, and Chao Dong.
\newblock {DiffBIR}: Towards blind image restoration with generative diffusion
  prior.
\newblock In \emph{European Conference on Computer Vision (ECCV)}, 2024.

\bibitem[Lipman et~al.(2023)Lipman, Chen, Ben-Hamu, Nickel, and
  Le]{lipman2023flow}
Yaron Lipman, Ricky T.~Q. Chen, Heli Ben-Hamu, Maximilian Nickel, and Matthew
  Le.
\newblock Flow matching for generative modeling.
\newblock In \emph{ICLR}, 2023.

\bibitem[Liu et~al.(2024{\natexlab{a}})Liu, Chen, Bai, Li, Chen, Wang, Ouyang,
  Zou, and Shi]{liu2024hyperds}
Zili Liu, Hao Chen, Lei Bai, Wenyuan Li, Keyan Chen, Zhengyi Wang, Wanli
  Ouyang, Zhengxia Zou, and Zhenwei Shi.
\newblock Observation-guided meteorological field downscaling at station scale:
  A benchmark and a new method.
\newblock \emph{arXiv preprint arXiv:2401.11960}, 2024{\natexlab{a}}.

\bibitem[Liu et~al.(2024{\natexlab{b}})Liu, Chen, Bai, Li, Ouyang, Zou, and
  Shi]{liu2024mambads}
Zili Liu, Hao Chen, Lei Bai, Wenyuan Li, Wanli Ouyang, Zhengxia Zou, and
  Zhenwei Shi.
\newblock {MambaDS}: Near-surface meteorological field downscaling with
  topography constrained selective state space modeling.
\newblock \emph{IEEE Transactions on Geoscience and Remote Sensing}, 62,
  2024{\natexlab{b}}.

\bibitem[Lopez-Gomez et~al.(2025)Lopez-Gomez, Wan, Zepeda-N{\'u}{\~n}ez,
  Schneider, Anderson, and Sha]{lopezgomez2025dynamical}
Ignacio Lopez-Gomez, Zhong~Yi Wan, Leonardo Zepeda-N{\'u}{\~n}ez, Tapio
  Schneider, John Anderson, and Fei Sha.
\newblock Dynamical-generative downscaling of climate model ensembles.
\newblock \emph{Proceedings of the National Academy of Sciences}, 122\penalty0
  (17):\penalty0 e2420288122, 2025.

\bibitem[Ma et~al.(2024)Ma, Zhu, Su, Du, Jiang, Tong, Lei, Yang, Pun, Lv,
  et~al.]{ma2024imdl}
Xiaochen Ma, Xuekang Zhu, Lei Su, Bo Du, Zhuohang Jiang, Bingkui Tong, Zeyu
  Lei, Xinyu Yang, Chi-Man Pun, Jiancheng Lv, et~al.
\newblock {IMDL-BenCo}: A comprehensive benchmark and codebase for image
  manipulation detection \& localization.
\newblock \emph{Advances in Neural Information Processing Systems},
  37:\penalty0 134591--134613, 2024.

\bibitem[Mardani et~al.(2025)Mardani, Brenowitz, Cohen, Pathak, Chen, Liu,
  Vahdat, Nabian, Ge, Subramaniam, Kashinath, Kautz, and
  Pritchard]{mardani2025corrdiff}
Morteza Mardani, Noah Brenowitz, Yair Cohen, Jaideep Pathak, Chieh-Yu Chen,
  Cheng-Chin Liu, Arash Vahdat, Mohammad~Amin Nabian, Tao Ge, Akshay
  Subramaniam, Karthik Kashinath, Jan Kautz, and Mike Pritchard.
\newblock Residual corrective diffusion modeling for km-scale atmospheric
  downscaling.
\newblock \emph{Communications Earth \& Environment}, 6:\penalty0 124, 2025.

\bibitem[Murphy(1999)]{murphy1999evaluation}
James Murphy.
\newblock An evaluation of statistical and dynamical techniques for downscaling
  local climate.
\newblock \emph{Journal of Climate}, 12\penalty0 (8):\penalty0 2256--2284,
  1999.

\bibitem[Nathaniel et~al.(2024)Nathaniel, Qu, Nguyen, Yu, Busecke, Grover, and
  Gentine]{nathaniel2024chaosbench}
Juan Nathaniel, Yongquan Qu, Tung Nguyen, Sungduk Yu, Julius Busecke, Aditya
  Grover, and Pierre Gentine.
\newblock {ChaosBench}: A multi-channel, physics-based benchmark for
  subseasonal-to-seasonal climate prediction.
\newblock In \emph{NeurIPS Datasets and Benchmarks Track}, 2024.

\bibitem[Ning et~al.(2023)Ning, Sangineto, Porrello, Calderara, and
  Cucchiara]{ning2023input}
Mang Ning, Enver Sangineto, Angelo Porrello, Simone Calderara, and Rita
  Cucchiara.
\newblock Input perturbation reduces exposure bias in diffusion models.
\newblock In \emph{International Conference on Machine Learning (ICML)}, 2023.

\bibitem[{NOAA National Geophysical Data Center}(2006)]{etopo2}
{NOAA National Geophysical Data Center}.
\newblock 2-minute gridded global relief data ({ETOPO2}) v2.
\newblock National Centers for Environmental Information, 2006.

\bibitem[Pyrina et~al.(2026)Pyrina, Imamovic, B{\"u}eler, Spirig, and
  Domeisen]{pyrina2026joint}
Maria Pyrina, Adel Imamovic, Dominik B{\"u}eler, Christoph Spirig, and Daniela
  I.~V. Domeisen.
\newblock Joint bias correction and downscaling of subseasonal forecasts via
  diffusion models.
\newblock \emph{Environmental Data Science}, 5:\penalty0 e22, 2026.

\bibitem[Rampal et~al.(2026)Rampal, Gonz{\'a}lez-Abad, Addison,
  et~al.]{rampal2026cordexmlbench}
Neelesh Rampal, Jose Gonz{\'a}lez-Abad, Henry Addison, et~al.
\newblock {CORDEX-ML-Bench}: A benchmark for data-driven regional climate
  downscaling---experiment design and overview.
\newblock \emph{arXiv preprint arXiv:2606.29172}, 2026.

\bibitem[Rasp et~al.(2024)Rasp, Hoyer, Merose, et~al.]{rasp2024weatherbench2}
Stephan Rasp, Stephan Hoyer, Alexander Merose, et~al.
\newblock {WeatherBench 2}: A benchmark for the next generation of data-driven
  global weather models.
\newblock \emph{Journal of Advances in Modeling Earth Systems}, 16\penalty0
  (6):\penalty0 e2023MS004019, 2024.

\bibitem[Rastogi et~al.(2025)Rastogi, Niu, Passarella,
  et~al.]{rastogi2025complementing}
D. Rastogi, H. Niu, L. Passarella, et~al.
\newblock Complementing dynamical downscaling with super-resolution
  convolutional neural networks.
\newblock \emph{Geophysical Research Letters}, 52\penalty0 (4):\penalty0
  e2024GL111828, 2025.

\bibitem[Ren et~al.(2023)Ren, Bao, Zhou, et~al.]{ren2023seamless}
Hong-Li Ren, Qing Bao, Chenguang Zhou, et~al.
\newblock Seamless prediction in {China}: A review.
\newblock \emph{Advances in Atmospheric Sciences}, 40\penalty0 (8):\penalty0
  1501--1520, 2023.

\bibitem[Ronneberger et~al.(2015)Ronneberger, Fischer, and
  Brox]{ronneberger2015unet}
Olaf Ronneberger, Philipp Fischer, and Thomas Brox.
\newblock {U-Net}: Convolutional networks for biomedical image segmentation.
\newblock In \emph{MICCAI}, pages 234--241, 2015.

\bibitem[Sha et~al.(2020)Sha, Gagne~II, West, and Stull]{sha2020unet}
Yingkai Sha, David~John Gagne~II, Gregory West, and Roland Stull.
\newblock Deep-learning-based gridded downscaling of surface meteorological
  variables in complex terrain. {Part I}: Daily maximum and minimum 2-m
  temperature.
\newblock \emph{Journal of Applied Meteorology and Climatology}, 59\penalty0
  (12):\penalty0 2057--2073, 2020.

\bibitem[Shang et~al.(2024)Shang, Shan, Liu, Wang, Wang, Zhang, and
  Zhang]{shang2024resdiff}
Shuyao Shang, Zhengyang Shan, Guangxing Liu, LunQian Wang, XingHua Wang, Zekai
  Zhang, and Jinglin Zhang.
\newblock {ResDiff}: Combining {CNN} and diffusion model for image
  super-resolution.
\newblock In \emph{AAAI Conference on Artificial Intelligence}, 2024.

\bibitem[Spekat et~al.(2011)Spekat, Enke, Kreienkamp, and
  Baumgart]{spekat2011climate}
Arne Spekat, Wolfgang Enke, Frank Kreienkamp, and Sonja Baumgart.
\newblock Climate signals on the regional scale derived with a statistical
  method: Relevance of the driving model's resolution.
\newblock \emph{Atmosphere}, 2\penalty0 (2):\penalty0 129--145, 2011.

\bibitem[Springenberg et~al.(2026)Springenberg, Otero, Xue, and
  Ma]{springenberg2026diffscale}
Maximilian Springenberg, Noelia Otero, Yuxin Xue, and Jackie Ma.
\newblock {DiffScale}: Continuous downscaling and bias correction of
  subseasonal wind speed forecasts using diffusion models.
\newblock \emph{Journal of Advances in Modeling Earth Systems}, 18\penalty0
  (3):\penalty0 e2025MS005282, 2026.

\bibitem[Sun et~al.(2025)Sun, Jing, Dai, Xiao, Xue, Sun, and
  Lu]{sun2025china3km}
Honglu Sun, Hao Jing, Zhixiang Dai, Sa Xiao, Wei Xue, Jian Sun, and Qifeng Lu.
\newblock China regional 3km downscaling based on residual corrective diffusion
  model.
\newblock \emph{arXiv preprint arXiv:2512.05377}, 2025.

\bibitem[Tomasi et~al.(2025)Tomasi, Franch, and Cristoforetti]{tomasi2025ldm}
Elena Tomasi, Gabriele Franch, and Marco Cristoforetti.
\newblock Can {AI} be enabled to perform dynamical downscaling? {A} latent
  diffusion model to mimic kilometer-scale {COSMO5.0\_CLM9} simulations.
\newblock \emph{Geoscientific Model Development}, 18:\penalty0 2051--2078,
  2025.

\bibitem[Tu et~al.(2025{\natexlab{a}})Tu, Fei, Yang, Ling, Chen, Liu, Chen,
  Fan, Ouyang, and Bai]{tu2025sgd}
Siwei Tu, Ben Fei, Weidong Yang, Fenghua Ling, Hao Chen, Zili Liu, Kun Chen,
  Hang Fan, Wanli Ouyang, and Lei Bai.
\newblock Satellite observations guided diffusion model for accurate
  meteorological states at arbitrary resolution.
\newblock In \emph{CVPR}, pages 28071--28080, 2025{\natexlab{a}}.

\bibitem[Tu et~al.(2025{\natexlab{b}})Tu, Xu, Yang, Bai, and Fei]{tu2025mods}
Siwei Tu, Jingyi Xu, Weidong Yang, Lei Bai, and Ben Fei.
\newblock {MODS}: Multi-source observations conditional diffusion model for
  meteorological state downscaling.
\newblock \emph{arXiv preprint arXiv:2506.14798}, 2025{\natexlab{b}}.

\bibitem[Vandal et~al.(2017)Vandal, Kodra, Ganguly, Michaelis, Nemani, and
  Ganguly]{vandal2017deepsd}
Thomas Vandal, Evan Kodra, Sangram Ganguly, Andrew Michaelis, Ramakrishna
  Nemani, and Auroop~R. Ganguly.
\newblock {DeepSD}: Generating high resolution climate change projections
  through single image super-resolution.
\newblock In \emph{ACM SIGKDD International Conference on Knowledge Discovery
  and Data Mining}, pages 1663--1672, 2017.

\bibitem[Vannitsem et~al.(2021)Vannitsem, Bremnes, Demaeyer,
  et~al.]{vannitsem2021statistical}
St{\'e}phane Vannitsem, John~Bj{\o}rnar Bremnes, Jonathan Demaeyer, et~al.
\newblock Statistical postprocessing for weather forecasts: Review, challenges,
  and avenues in a big data world.
\newblock \emph{Bulletin of the American Meteorological Society}, 102\penalty0
  (3):\penalty0 E681--E699, 2021.

\bibitem[Vitart and Robertson(2018)]{vitart2018s2s}
Fr{\'e}d{\'e}ric Vitart and Andrew~W. Robertson.
\newblock The sub-seasonal to seasonal prediction project ({S2S}) and the
  prediction of extreme events.
\newblock \emph{npj Climate and Atmospheric Science}, 1:\penalty0 3, 2018.

\bibitem[Vitart et~al.(2017)Vitart, Ardilouze, Bonet, et~al.]{vitart2017s2s}
Fr{\'e}d{\'e}ric Vitart, Constantin Ardilouze, Axel Bonet, et~al.
\newblock The subseasonal to seasonal ({S2S}) prediction project database.
\newblock \emph{Bulletin of the American Meteorological Society}, 98\penalty0
  (1):\penalty0 163--173, 2017.

\bibitem[Watt and Mansfield(2024)]{watt2024generative}
Robbie~A. Watt and Laura~A. Mansfield.
\newblock Generative diffusion-based downscaling for climate.
\newblock \emph{arXiv preprint arXiv:2404.17752}, 2024.

\bibitem[Wetherell(2026)]{wetherell2026flow}
Tom Wetherell.
\newblock Flow matching for convective-scale precipitation downscaling.
\newblock \emph{arXiv preprint arXiv:2606.00281}, 2026.

\bibitem[White et~al.(2017)White, Carlsen, Robertson,
  et~al.]{white2017potential}
Christopher~J. White, Henrik Carlsen, Andrew~W. Robertson, et~al.
\newblock Potential applications of subseasonal-to-seasonal ({S2S})
  predictions.
\newblock \emph{Meteorological Applications}, 24\penalty0 (3):\penalty0
  315--325, 2017.

\bibitem[Wolpert(1992)]{wolpert1992stacked}
David~H. Wolpert.
\newblock Stacked generalization.
\newblock \emph{Neural Networks}, 5\penalty0 (2):\penalty0 241--259, 1992.

\bibitem[Wood et~al.(2004)Wood, Leung, Sridhar, and
  Lettenmaier]{wood2004hydrologic}
Andrew~W. Wood, L.~Ruby Leung, V. Sridhar, and Dennis~P. Lettenmaier.
\newblock Hydrologic implications of dynamical and statistical approaches to
  downscaling climate model outputs.
\newblock \emph{Climatic Change}, 62:\penalty0 189--216, 2004.

\bibitem[Wu et~al.(2026)Wu, Pan, Lin, Wu, Wang, and Zhao]{wu2026staukan}
Xi Wu, Zhigeng Pan, Xianxuan Lin, Tianming Wu, Shuang Wang, and Mengchu Zhao.
\newblock Subseasonal temperature forecast refinement via multisource
  atmospheric factor fusion and terrain-aware {Token-KAN}, 2026.
\newblock Environmental Research Communications, accepted.

\bibitem[Zhong et~al.(2024)Zhong, Du, Chen, et~al.]{zhong2024transformer}
X. Zhong, F. Du, L. Chen, et~al.
\newblock Investigating transformer-based models for spatial downscaling and
  correcting biases of near-surface temperature and wind-speed forecasts.
\newblock \emph{Quarterly Journal of the Royal Meteorological Society},
  150\penalty0 (758):\penalty0 275--289, 2024.

\bibitem[Zhu et~al.(2025)Zhu, Ma, Su, Jiang, Du, Wang, Lei, Feng, Pun, and
  Zhou]{zhu2025mesoscopic}
Xuekang Zhu, Xiaochen Ma, Lei Su, Zhuohang Jiang, Bo Du, Xiwen Wang, Zeyu Lei,
  Wentao Feng, Chi-Man Pun, and Ji-Zhe Zhou.
\newblock Mesoscopic insights: Orchestrating multi-scale \& hybrid architecture
  for image manipulation localization.
\newblock In \emph{Proceedings of the AAAI Conference on Artificial
  Intelligence}, pages 11022--11030, 2025.

\bibitem[Zhu et~al.(2026{\natexlab{a}})Zhu, Feng, Wang, Wang, Ma, Du, Jiang,
  Qu, Ye, Du, et~al.]{zhu2026can}
Xuekang Zhu, Kaiwen Feng, Ruifeng Wang, Xiwen Wang, Xiaochen Ma, Bo Du,
  Changjiang Jiang, Chenfan Qu, Songyu Ye, Xia Du, et~al.
\newblock Can we model the artifacts explicitly? disentangle artifacts via
  pairwise edit relations for image manipulation localization.
\newblock \emph{arXiv preprint arXiv:2610.07916}, 2026{\natexlab{a}}.

\bibitem[Zhu et~al.(2026{\natexlab{b}})Zhu, Zhou, Feng, Qu, Wang, Wang, Zhou,
  and Liu]{zhu2026revisiting}
Xuekang Zhu, Ji-Zhe Zhou, Kaiwen Feng, Chenfan Qu, Xiwen Wang, Yunfei Wang,
  Liting Zhou, and Jian Liu.
\newblock Revisiting image manipulation localization under realistic
  manipulation scenarios.
\newblock In \emph{Proceedings of the IEEE/CVF Conference on Computer Vision
  and Pattern Recognition}, pages 7198--7207, 2026{\natexlab{b}}.

\end{thebibliography}
